\documentclass[10pt,twocolumn,letterpaper]{article}

\ifdefined\XeTeXversion\usepackage[OT1]{fontenc}\fi
\PassOptionsToPackage{table}{xcolor}
\usepackage[pagenumbers]{cvpr}      %
\usepackage{multirow}
\usepackage{cuted} %

\usepackage{currfile} %
\usepackage{graphicx}
\usepackage{bigstrut}
\usepackage[table]{xcolor}
\usepackage{caption} %

\usepackage{xcolor}
\usepackage[normalem]{ulem}
\usepackage{amsmath}

\definecolor{cvprblue}{rgb}{0.21,0.49,0.74}
\usepackage[pagebackref,breaklinks,colorlinks,allcolors=cvprblue]{hyperref}
\makeatletter
\renewcommand{\paragraph}{%
  \@startsection{paragraph}{4}%
  {\z@}{0.5em}{-0.5em}%
  {\normalfont\normalsize\bfseries}%
}
\makeatother

\def\confName{CVPR}
\def\confYear{2027}

\title{The Evaluator Within: Uncovering Emergent Self-Evaluation\\ in Embodied Models}

\author{
  Yongkang Deng\textsuperscript{1}\quad Weijie Tu\textsuperscript{2}\quad Zhirui Fang\textsuperscript{3}\quad Samith Va\textsuperscript{4}\\[2pt]
  Pengxu Wei\textsuperscript{5}\quad Xiu Li\textsuperscript{4}\quad Jianbin Jiao\textsuperscript{1}\thanks{Corresponding authors.}\quad Weijian Deng\textsuperscript{4}\footnotemark[1]\\[5pt]
  {\small \textsuperscript{1}University of the Chinese Academy of Sciences\quad \textsuperscript{2}Australian National University}\\
  {\small \textsuperscript{3}Nanyang Technological University\quad \textsuperscript{4}Tsinghua University\quad \textsuperscript{5}Sun Yat-sen University}
}
\hypersetup{pdftitle={The Evaluator Within: Uncovering Emergent Self-Evaluation in Embodied Models}, pdfauthor={Yongkang Deng, Weijie Tu, Zhirui Fang, Samith Va, Pengxu Wei, Xiu Li, Jianbin Jiao, Weijian Deng}}

\begin{document}
\maketitle
\begin{abstract}
How much does an embodied model reveal about its own execution reliability through the actions it generates? Recent work demonstrates the promise of intrinsic self-evaluation, but its measured effectiveness depends on how action predictions are converted into execution-level scores. We investigate whether conventional scoring underestimates this capability and identify the choices that better expose the underlying reliability evidence. We present an empirical reassessment of intrinsic self-evaluation across autoregressive and diffusion- or flow-based embodied models. On the same recorded executions, we examine how token selection, action-prediction alignment, normalization, and temporal aggregation affect two intrinsic signals: action-token confidence and consistency between successive action chunks. We find that these choices can substantially change how well the signals distinguish successful from failed executions. Guided by this analysis, we construct simple scores that convert outputs already produced during action generation into execution-level scores, without auxiliary detector training, additional action samples, or labeled target-task calibration. Experiments on LIBERO-Reflect and LIBERO-Plus, supplemented by real-world manipulation, demonstrate that intrinsic self-evaluation can be stronger than conventional scoring suggests.
\end{abstract}

\section{Introduction}
\label{sec:intro}

Embodied models translate visual observations and language instructions into actions~\cite{kim2024openvla,intelligence2025pi,intelligence2025pi_,cosmospolicy,fang2026emerge}, yet their executions can fail when objects, viewpoints, or environmental conditions change~\cite{li2025simpler,fei2025libero,zhou2025libero,chen2026robodojo}. Assessing execution reliability is therefore important when explicit outcome feedback is unavailable~\cite{gu2025safe,hideandseek,fiper}. The policy's own predictions offer a natural source of evidence: uncertain action tokens or inconsistent action plans may reveal difficulty before the task outcome is known. This raises a basic question: how much does an embodied model reveal about its own execution reliability through the actions it generates?

Recent work demonstrates the promise of policy-derived reliability assessment. Learned detectors such as SAFE and Hide-and-Seek extract outcome-related patterns from policy features using labeled rollouts~\cite{gu2025safe,hideandseek}. Other approaches estimate uncertainty through repeated action sampling or policy perturbations~\cite{fiper,romer2026vfd,lee2026pfd}. VLA-FAIL combines feature novelty with consistency between overlapping action chunks without training an auxiliary detector, although its feature-based component requires reference statistics from training data~\cite{seligmann2026vlafail}. Here, we focus on intrinsic self-evaluation from outputs already produced during ordinary action generation, without auxiliary detector training or additional policy inference.

However, the measured effectiveness of intrinsic self-evaluation depends on how these outputs are converted into execution-level scores. Confidence varies across token positions, action components, and prediction steps; recovering reliability evidence requires deciding what to compare and how to aggregate it. Averaging token confidence can dilute localized uncertainty, while comparing reconstructed positions can mix reference-position offsets with disagreement about future motion. Temporal averaging can further obscure brief intervals of low confidence. Consequently, weak discrimination under a conventional score need not imply that the underlying predictions contain little reliability evidence. We investigate whether conventional scoring underestimates intrinsic self-evaluation and identify the choices that better expose this evidence.

\begin{figure*}[t]
  \centering
  \includegraphics[width=\textwidth]{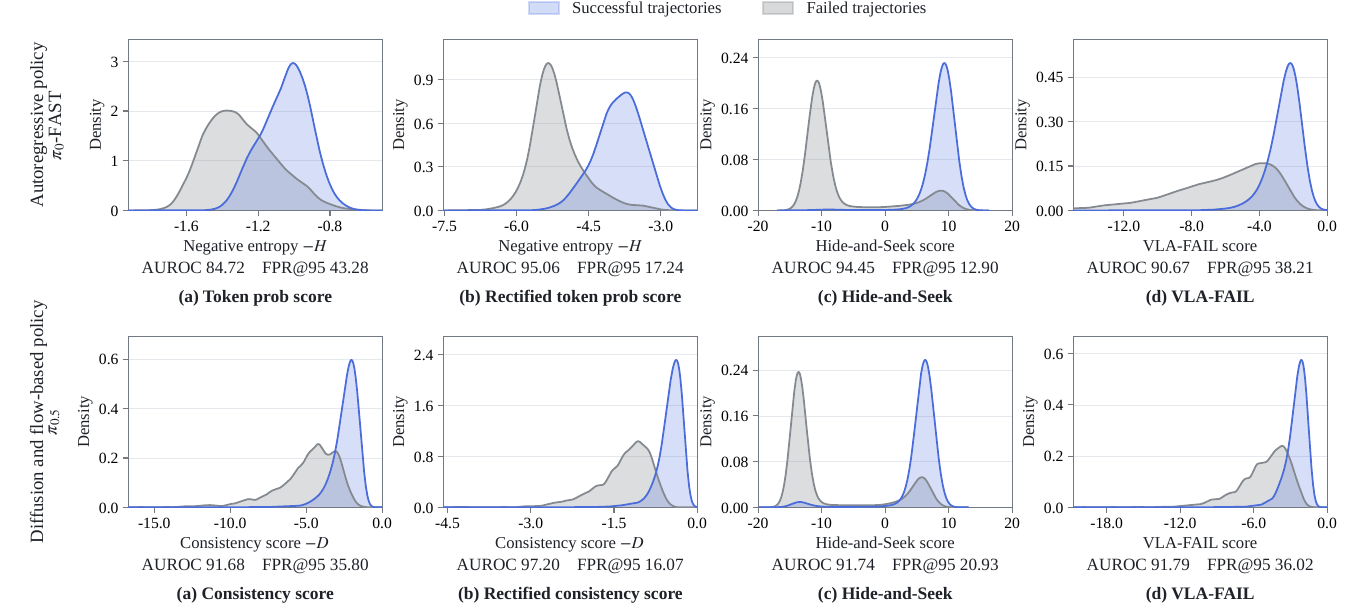}
\caption{\textbf{Rectifying intrinsic scores improves reliability assessment on LIBERO-Plus.}
Rows show $\pi_0$-FAST (top) and $\pi_{0.5}$ (bottom).
Columns (a,b) compare conventional and rectified scores.
Token rectification uses action-vocabulary negative entropy and least-confident token reduction (Sec.~\ref{sec:method_predictive}); consistency uses aligned increments, full-chunk normalization, and the largest overlapping-action discrepancy before negation (Sec.~\ref{sec:method_behavioral}).
Both use lowest-confidence-window pooling (Sec.~\ref{sec:method_temporal}).
Columns (c,d) show Hide-and-Seek~\cite{hideandseek}, which requires detector training, and training-free VLA-FAIL~\cite{seligmann2026vlafail}, respectively.
Blue/gray denote separately normalized success/failure densities; higher scores indicate greater reliability.
AUROC ($\uparrow$) and FPR@95 ($\downarrow$) are percentages, with success positive.}
  \label{fig:libero_plus_scores}
\end{figure*}

We address this question through an empirical reassessment across autoregressive and diffusion- or flow-based policies. We revisit two intrinsic signals: action-token confidence and consistency between successive action chunks. Crucially, we compare scoring configurations on identical recorded executions for each policy, holding predictions, actions, and outcomes fixed. Differences in discrimination between successful and failed executions therefore reflect scoring choices rather than changes in policy behavior. Our analysis separates the extraction of step-level evidence through token selection, vocabulary restriction, motion alignment, normalization, and reduction from its aggregation over the trajectory.

These comparisons guide simple rectified scores that recover stronger reliability evidence from existing predictions. For autoregressive policies, we focus confidence estimation on action-token alternatives and retain the most uncertain action token. For overlapping action chunks, we compare aligned translation increments and normalize discrepancies using the full current chunk. Both signals use the same temporal aggregation to retain low-confidence intervals. Figure~\ref{fig:libero_plus_scores} illustrates the effect on LIBERO-Plus: rectifying token confidence raises AUROC from 84.72\% to 95.06\% for $\pi_0$-FAST, while rectifying action consistency raises it from 91.68\% to 97.20\% for $\pi_{0.5}$. In these examples, the rectified scores exceed the AUROC of VLA-FAIL, which requires no auxiliary detector training, and are competitive with the learned Hide-and-Seek detector. Thus, scoring alone can make intrinsic signals competitive with methods that use reference feature statistics or outcome-supervised detector training.

Experiments on LIBERO-Reflect and LIBERO-Plus cover six vision-language-action models (\textit{e.g.}, OpenVLA~\cite{kim2024openvla} and $\pi_{0.5}$~\cite{intelligence2025pi_}) and two world-action models (Fast-WAM~\cite{fastwam} and Cosmos Policy~\cite{cosmospolicy}), with additional validation on real-world manipulation. Across trajectory assessment and online monitoring, our rectified scores recover reliability evidence obscured by conventional scoring.

\section{Related Work}
\label{sec:rel_work}

\paragraph{Learning to Detect and Predict Failures.}
Learned monitors estimate failure risk from execution observations or policy features. SAFE~\cite{gu2025safe} trains a multitask detector on internal VLA features using successful and failed rollouts, and evaluates its generalization to unseen tasks. Hide-and-Seek~\cite{hideandseek} addresses the temporal ambiguity of trajectory-level labels: inter- and intra-trajectory contrastive objectives localize failure-indicative steps without step-level annotations. Complementary sparse-autoencoder analysis connects outcome-predictive features to interpretable execution behaviors~\cite{rogers2026dovlas}. ReAP~\cite{liu2026reap} extends observation-based detection with an action-conditioned predictor of future failure representations, allowing proposed action consequences to inform the risk estimate. Together, they demonstrate the value of learning outcome-related structure from execution data. Our work complements this direction by examining how effectively fixed scoring procedures extract reliability evidence from action-generation outputs, without training an auxiliary outcome detector or dynamics predictor.

\paragraph{Uncertainty and Intrinsic Self-Evaluation.}
Recent work estimates execution reliability from the uncertainty and consistency of robot policies. FIPER~\cite{fiper} combines observation novelty with entropy estimated from sampled action chunks, using successful rollouts for fitting and calibration without requiring failure examples. PFD~\cite{lee2026pfd} measures action disagreement under low-rank weight perturbations. VLA-FAIL~\cite{seligmann2026vlafail} combines last-layer feature novelty with consistency between overlapping action chunks, obtaining temporal consistency evidence without additional action sampling. We revisit intrinsic self-evaluation in embodied policies, showing that their action-generation outputs can provide stronger evidence of execution reliability than conventional scoring suggests. Across autoregressive and diffusion- or flow-based policies, we examine underexplored choices in step-level evidence extraction and temporal aggregation, identifying how simple scoring procedures can better preserve outcome-related distinctions for trajectory assessment and real-time monitoring.

\section{Intrinsic Self-Evaluation}
\label{sec:method}

\subsection{Problem and Analysis Setting}
\label{sec:method_problem}

\paragraph{Task definition.}
We consider intrinsic self-evaluation of a frozen embodied policy: assessing execution reliability from outputs already produced during action generation. Given a complete trajectory, the objective is to assign a reliability score that distinguishes successful from failed executions, with higher scores indicating greater reliability.

\paragraph{Study overview.}
We examine whether conventional scoring obscures reliability evidence already present in policy predictions, focusing on how this evidence is extracted and aggregated. We first construct a confidence score at each policy inference step using action-token confidence for autoregressive policies (Sec.~\ref{sec:method_predictive}) or consistency between overlapping action predictions for chunk-generating policies (Sec.~\ref{sec:method_behavioral}). We then aggregate the resulting inference-step scores $\{S_t\}_{t=1}^{N}$ into a trajectory-level score (Sec.~\ref{sec:method_temporal}). Our comparisons examine token selection, prediction alignment, normalization, reduction within each prediction, and temporal aggregation. For each policy, all scoring configurations use identical recorded executions, holding predictions, actions, and outcomes fixed to isolate the effects of scoring. Score construction requires neither auxiliary detector training nor additional policy forward passes. Outcome labels are used only to evaluate how well the scores distinguish successful from failed executions.

\subsection{Step-Level Action Confidence for Autoregressive Policies}
\label{sec:method_predictive}

\paragraph{From token confidence to execution reliability.}
Autoregressive policies generate tokens sequentially and decode them into executable actions~\cite{kim2024openvla,fast,starvla}. Their predictive distributions provide intrinsic confidence signals without additional policy inference. Conventional scoring averages confidence across generated tokens or selects the most uncertain token~\cite{huang2025look,gu2025safe,tu2025ranked}. However, the resulting score depends on which positions are included, which vocabulary defines uncertainty, and how token-level evidence is reduced. We assess whether conventional scoring choices obscure evidence of execution reliability.

\paragraph{Action-focused confidence estimation.}
At inference step $t$, let $W_t=[w_{t,1},\ldots,w_{t,m_t}]$ denote the generated sequence and $P_{t,j}$ the predictive distribution at position $j$. Some generated tokens, such as special symbols or modality prefixes, are excluded from action decoding. We retain only positions indexed by $\mathcal{I}_t$, the tokens used by the action decoder:
\begin{equation}
\widetilde{W}_t=[w_{t,j}]_{j\in\mathcal{I}_t}.
\end{equation}
Selecting these positions does not remove probability mass assigned to unrelated vocabulary entries. We therefore also restrict each retained distribution to the action-token vocabulary $\mathcal{V}_{\mathrm{act}}$ and renormalize:
\begin{equation}
\widetilde{P}_{t,j}(v)
=\frac{P_{t,j}(v)}{\sum_{v'\in\mathcal{V}_{\mathrm{act}}}P_{t,j}(v')},
\qquad v\in\mathcal{V}_{\mathrm{act}}.
\label{eq:et_action_distribution}
\end{equation}
Let $\widetilde{p}_{t,j}=\widetilde{P}_{t,j}(w_{t,j})$ and $\widetilde{H}_{t,j}$ denote the generated token's probability and the entropy of this restricted distribution. We measure token-level confidence $\widetilde{c}_{t,j}$ using either $\log\widetilde{p}_{t,j}$ or $-\widetilde{H}_{t,j}$, so higher values indicate greater confidence. Position selection focuses the score on tokens used for action decoding, while vocabulary restriction measures uncertainty among action-token alternatives.

\paragraph{Reducing token confidence to a step-level score.}
We compare four reductions over the selected positions: \emph{first}, \emph{last}, \emph{average}, and \emph{least confident}. First and last probe confidence at different stages of autoregressive generation, with the latter conditioned on the intervening generated tokens. Average summarizes confidence across positions, whereas least confident preserves the largest uncertainty that averaging may dilute. Let $j_{\mathrm{f}}$ and $j_{\mathrm{l}}$ index the first and last selected tokens. The corresponding step-level scores are
\begin{equation}
\begin{aligned}
S_t^{\mathrm{first}} &= \widetilde{c}_{t,j_{\mathrm{f}}},
&\qquad S_t^{\mathrm{last}} &= \widetilde{c}_{t,j_{\mathrm{l}}},\\
S_t^{\mathrm{avg}} &= \frac{1}{|\mathcal{I}_t|}\sum_{j\in\mathcal{I}_t}\widetilde{c}_{t,j},
&\qquad S_t^{\mathrm{least}} &= \min_{j\in\mathcal{I}_t}\widetilde{c}_{t,j}.
\end{aligned}
\label{eq:et_token_aggregation}
\end{equation}
Table~\ref{tab:latent_readout_ablation} compares these reductions with temporal aggregation fixed, separating token reduction from aggregation over execution time (Sec.~\ref{sec:method_temporal}). Figure~\ref{fig:libero_plus_scores} (top) illustrates the improved trajectory separation obtained by combining rectified token confidence with temporal aggregation.

\par\smallskip
\begingroup
\setlength{\fboxsep}{6pt}
\noindent\fcolorbox{gray!35}{gray!5}{%
\parbox{\dimexpr\linewidth-2\fboxsep-2\fboxrule\relax}{%
\textbf{Takeaway Message.}
Our final token-confidence score uses negative entropy at positions used for action decoding, computed after renormalizing predictive distributions over the action-token vocabulary. We take the minimum confidence across these positions to obtain $S_t$, preserving the most uncertain action token as step-level reliability evidence.
}}
\endgroup
\par\smallskip

\subsection{Step-Level Action Consistency for Diffusion- or Flow-Based Policies}
\label{sec:method_behavioral}

\paragraph{Comparing overlapping predictions.}
For diffusion- or flow-based policies, successive action-chunk predictions can provide intrinsic reliability evidence without requiring categorical action-token probabilities.
After executing the first $R<H$ actions of a chunk, its remaining predictions overlap with the first $H-R$ actions of the next chunk.
These overlapping predictions describe the same future control steps, conditioned on observations obtained at different times.
Consistency therefore measures whether the predicted plan remains stable as execution proceeds and new observations arrive, without additional action sampling.
The same formulation also applies to autoregressive policies that generate action chunks.

VLA-FAIL~\cite{seligmann2026vlafail} compares absolute end-effector positions over this overlap, dividing differences along each axis by the range of positions in the current overlapping prefix before averaging across axes and steps. We examine how motion alignment, normalization horizon, action components, and reduction across overlapping actions affect the reliability evidence recovered from these predictions.

\paragraph{Aligning predicted motion.}
For policies that predict translation increments, absolute positions are reconstructed from each chunk's reference position. At replanning, the position anticipated by the previous chunk may differ from the observed position used by the current chunk, for example when contact prevents commanded motion from being fully realized. This introduces an offset throughout the overlap, even if both chunks predict identical subsequent movements. Absolute-position disagreement thus combines tracking error already present at replanning with disagreement about future motion.

To isolate agreement in predicted motion, we compare individual translation increments at corresponding future control steps in a common coordinate frame:
\begin{equation}
\mathbf{e}^{t}_{i}=\mathbf{u}^{t-1}_{R+i}-\mathbf{u}^{t}_{i},
\qquad i=1,\ldots,H-R,
\label{eq:et_increment_discrepancy}
\end{equation}
where $\mathbf{u}^{t}_{i}\in\mathbb{R}^{3}$ is the translation increment at step $i$ of chunk $t$. This avoids reference-position offsets and accumulation of discrepancies across the prediction horizon.

\paragraph{Normalizing action discrepancies.}
A discrepancy should be interpreted relative to predicted variation: the same mismatch may be more consequential during a small, precise movement than a large movement. Let $b^{t}_{i,k}$ denote component $k$ of the compared action representation, using translation increments in the aligned configuration. We normalize each component by its range in the current prediction:
\begin{equation}
s^{(L)}_{t,k}=\max_{1\leq j\leq L}b^{t}_{j,k}-\min_{1\leq j\leq L}b^{t}_{j,k},
\quad L\in\{H-R,H\}.
\label{eq:et_normalization_scale}
\end{equation}
Overlapping-prefix normalization uses $L=H-R$; full-chunk normalization uses $L=H$. Both compare the same overlapping actions, changing only the horizon used to calculate the scale. The full chunk provides a longer reference horizon and can reduce amplification when the overlapping prefix varies little.
For selected components $\mathcal{K}$, the normalized discrepancy is
$d_{t,i}=\frac{1}{K}\sum_{k\in\mathcal{K}}
\frac{\left|b^{t-1}_{R+i,k}-b^{t}_{i,k}\right|}{\max(s^{(L)}_{t,k},\epsilon)},$
where $K=|\mathcal{K}|$ and $\epsilon>0$ prevents division by a vanishing range. We compare translation-only scoring (XYZ) with scoring that includes rotation and gripper components where available (XYZ+R+G). Figure~\ref{fig:alignment_components_comparison} evaluates component selection, alignment, and normalization horizon.

\paragraph{Reducing discrepancies to step-level score.}
We compare the first, last, average, and largest discrepancy over the overlap. Negating each reduction yields a step-level score $S_t$, with higher values indicating greater consistency. Average summarizes agreement overall, whereas the largest discrepancy captures its least-consistent action. Table~\ref{tab:latent_refinement_ablation} compares these reductions with the discrepancy formulation fixed. Figure~\ref{fig:libero_plus_scores} (bottom) shows that combining rectified consistency with temporal aggregation improves the separation of successful and failed trajectories.

\par\smallskip
\begingroup
\setlength{\fboxsep}{6pt}
\noindent\fcolorbox{gray!35}{gray!5}{%
\parbox{\dimexpr\linewidth-2\fboxsep-2\fboxrule\relax}{%
\textbf{Takeaway Message.}
Our final consistency score compares aligned action increments, uses full-chunk normalization, and takes the largest discrepancy over overlapping actions. The resulting step-level confidence is $S_t=-\max_{1\leq i\leq H-R}d_{t,i}$, with higher values indicating greater agreement between successive predictions.
}}
\endgroup
\par\smallskip

\begin{table*}[t]
    \centering
    \caption{\textbf{Step-level action confidence and trajectory-level aggregation for autoregressive policies on LIBERO-Reflect.}
Probability-based and entropy-based confidence use selected action-token positions (Sec.~\ref{sec:method_predictive}).
\textbf{Top:} Token reductions under \textit{Worst} aggregation; Least-confident selects minimum token confidence.
\textbf{Bottom:} trajectory-level aggregation with Least-confident reduction fixed.
Average pools inference-step scores; Worst selects the lowest-confidence 10-control-step window; Bottom averages the lowest-confidence 10\% of windows (Sec.~\ref{sec:method_temporal}).
AUROC ($\uparrow$), FPR@95 ($\downarrow$, abbreviated FPR), and gray policy success rates are percentages.
Best and second-best results within each block are \textbf{bolded} and \underline{underlined}, respectively; shaded rows denote our default choices.
Least-confident token reduction gives the highest probability-based AUROC across all three policies, while entropy-based rankings vary. With token reduction fixed, Worst-window pooling gives the highest AUROC for every policy and confidence signal.}
    \label{tab:latent_readout_ablation}

    \footnotesize
    \setlength{\tabcolsep}{4.5pt}
    \renewcommand{\arraystretch}{1.35}

    \resizebox{\textwidth}{!}{%
    \begin{tabular}{@{}c@{\hspace{6pt}}l*{6}{cc}@{}}
    \toprule
    & \multirow{3}{*}{\small\textbf{Strategy}}
     & \multicolumn{6}{c}{\textbf{Token probability}}
     & \multicolumn{6}{c}{\textbf{Token entropy}} \\
    \cmidrule(lr){3-8}\cmidrule(lr){9-14}
    &
     & \multicolumn{2}{c}{\makebox[0pt][c]{$\pi_0$-FAST~\cite{fast}}}
     & \multicolumn{2}{c}{\makebox[0pt][c]{StarVLA-FAST~\cite{starvla}}}
     & \multicolumn{2}{c}{\makebox[0pt][c]{OpenVLA~\cite{kim2024openvla}}}
     & \multicolumn{2}{c}{\makebox[0pt][c]{$\pi_0$-FAST~\cite{fast}}}
     & \multicolumn{2}{c}{\makebox[0pt][c]{StarVLA-FAST~\cite{starvla}}}
     & \multicolumn{2}{c}{\makebox[0pt][c]{OpenVLA~\cite{kim2024openvla}}} \\
    \cmidrule(lr){3-4}\cmidrule(lr){5-6}\cmidrule(lr){7-8}
    \cmidrule(lr){9-10}\cmidrule(lr){11-12}\cmidrule(lr){13-14}
    &
     & {\scriptsize AUROC\,$\uparrow$} & {\scriptsize FPR\,$\downarrow$}
     & {\scriptsize AUROC\,$\uparrow$} & {\scriptsize FPR\,$\downarrow$}
     & {\scriptsize AUROC\,$\uparrow$} & {\scriptsize FPR\,$\downarrow$}
     & {\scriptsize AUROC\,$\uparrow$} & {\scriptsize FPR\,$\downarrow$}
     & {\scriptsize AUROC\,$\uparrow$} & {\scriptsize FPR\,$\downarrow$}
     & {\scriptsize AUROC\,$\uparrow$} & {\scriptsize FPR\,$\downarrow$} \\
    \midrule

    \multirow[c]{5}{*}{\rotatebox[origin=c]{90}{\scriptsize\bfseries Step-level Score}}
     & \textcolor{gray}{\scriptsize Success rate}
     & \multicolumn{2}{c}{\textcolor{gray}{\scriptsize 47.45}}
     & \multicolumn{2}{c}{\textcolor{gray}{\scriptsize 45.70}}
     & \multicolumn{2}{c}{\textcolor{gray}{\scriptsize 34.60}}
     & \multicolumn{2}{c}{\textcolor{gray}{\scriptsize 47.45}}
     & \multicolumn{2}{c}{\textcolor{gray}{\scriptsize 45.70}}
     & \multicolumn{2}{c}{\textcolor{gray}{\scriptsize 34.60}} \\
    & First token
     & 70.48 & 67.43 & \underline{85.25} & 50.41 & 74.52 & 71.98
     & 73.10 & 61.90 & \textbf{85.09} & \textbf{44.20} & 74.91 & 75.99 \\
    & Last token
     & 66.87 & 87.86 & 72.49 & 77.99 & 76.38 & 68.20
     & 68.03 & 85.95 & 72.07 & 77.35 & 76.83 & \underline{68.16} \\
    & Average
     & \underline{78.36} & \textbf{52.86} & 84.01 & \underline{48.02} & \underline{80.34} & \textbf{60.24}
     & \textbf{81.28} & \textbf{44.43} & 78.55 & 59.16 & \underline{80.19} & \textbf{61.43} \\
    & \cellcolor{gray!15}Least-confident
     & \cellcolor{gray!15}\textbf{81.15} & \cellcolor{gray!15}\underline{54.48}
     & \cellcolor{gray!15}\textbf{86.18} & \cellcolor{gray!15}\textbf{45.99}
     & \cellcolor{gray!15}\textbf{82.99} & \cellcolor{gray!15}\underline{61.43}
     & \cellcolor{gray!15}\underline{81.17} & \cellcolor{gray!15}\underline{46.67}
     & \cellcolor{gray!15}\underline{84.39} & \cellcolor{gray!15}\underline{47.10}
     & \cellcolor{gray!15}\textbf{82.27} & \cellcolor{gray!15}70.49 \\

    \midrule

    \multirow[c]{3}{*}{\rotatebox[origin=c]{90}{\scriptsize\bfseries Aggregation}}
     & Average
     & 62.50 & 61.71 & 81.02 & \textbf{39.50} & 68.57 & \underline{61.05}
     & 66.34 & \underline{48.67} & \underline{83.23} & \textbf{35.45} & 71.30 & \textbf{55.58} \\
    & \cellcolor{gray!15}Worst
     & \cellcolor{gray!15}\textbf{81.15} & \cellcolor{gray!15}\textbf{54.48}
     & \cellcolor{gray!15}\textbf{86.18} & \cellcolor{gray!15}45.99
     & \cellcolor{gray!15}\textbf{82.99} & \cellcolor{gray!15}61.43
     & \cellcolor{gray!15}\textbf{81.17} & \cellcolor{gray!15}\textbf{46.67}
     & \cellcolor{gray!15}\textbf{84.39} & \cellcolor{gray!15}47.10
     & \cellcolor{gray!15}\textbf{82.27} & \cellcolor{gray!15}70.49 \\
    & Bottom
     & \underline{71.97} & \underline{61.43} & \underline{83.47} & \underline{44.38} & \underline{80.24} & \textbf{59.56}
     & \underline{75.93} & 50.05 & 82.49 & \underline{45.95} & \underline{80.30} & \underline{67.85} \\
    \bottomrule
    \end{tabular}%
    }
\end{table*}

\subsection{Trajectory-Level Aggregation}
\label{sec:method_temporal}

\paragraph{Aggregating step-level confidence.}
Sections~\ref{sec:method_predictive} and~\ref{sec:method_behavioral} produce inference-step scores $\{S_t\}_{t=1}^{N}$, with higher values indicating greater reliability. We apply the same temporal aggregation to both policy types. A trajectory-wide average may dilute brief low-confidence intervals, whereas selecting a single low score may overemphasize transient fluctuations. We therefore compare three operators: \emph{Average}, \emph{Worst}, and \emph{Bottom}.

Average computes the mean over inference steps. For Worst and Bottom, we assign each $S_t$ to the control steps executed before the next inference and compute sliding-window means over $\tau$ control steps, with a stride of one control step. A trajectory shorter than $\tau$ contributes a single window. Let $\{w_j\}_{j=1}^{M}$ denote these means, ordered as $w_{(1)}\leq\cdots\leq w_{(M)}$. The trajectory-level scores are
\begin{equation}
\begin{aligned}
S_{\mathrm{Average}}&=\frac{1}{N}\sum_{t=1}^{N}S_t,
&\quad S_{\mathrm{Worst}}&=\min_j w_j,\\[-2pt]
S_{\mathrm{Bottom}}&=\frac{1}{m}\sum_{j=1}^{m}w_{(j)},
& m&=\lceil0.1M\rceil.
\end{aligned}
\label{eq:trajectory_aggregation}
\end{equation}
Worst selects the lowest-confidence window, while Bottom averages the lowest-confidence 10\% of windows. We compare these operators on identical recorded executions with step-level scoring fixed, isolating how temporal aggregation affects success and failure discrimination. Figure~\ref{fig:libero_plus_scores} shows the resulting trajectory-score distributions when lowest-confidence-window aggregation is combined with rectified token confidence and action consistency.

\par\smallskip
\begingroup
\setlength{\fboxsep}{6pt}
\noindent\fcolorbox{gray!35}{gray!5}{%
\parbox{\dimexpr\linewidth-2\fboxsep-2\fboxrule\relax}{%
\textbf{Takeaway Message.}
We use the lowest-confidence window to obtain the final trajectory score $S_{\mathrm{Worst}}$. The same aggregation operates on action-token confidence and action-consistency scores, providing a common trajectory-level assessment for both policy types.
}}
\endgroup
\par\smallskip

\section{Experiments}
\label{sec:Experiments}

\begin{table*}[t]
    \centering
    \caption{\textbf{Step-level action consistency and trajectory-level aggregation for diffusion- or flow-based policies on LIBERO-Reflect.}
    We additionally include $\pi_0$-FAST as an autoregressive policy that predicts action chunks.
    Discrepancies use aligned actions and full-chunk normalization (Sec.~\ref{sec:method_behavioral}), with predictions and outcomes held fixed across configurations.
    \textbf{Top:} Reductions over overlapping actions, under \textit{Worst} temporal aggregation. Least-consistent selects the largest discrepancy before negation to obtain $S_t$.
    \textbf{Bottom:} trajectory-level aggregation with Least-consistent reduction fixed. Worst selects the lowest-confidence window; Bottom averages the lowest-confidence 10\% of windows (Sec.~\ref{sec:method_temporal}).
    AUROC ($\uparrow$), FPR@95 ($\downarrow$, abbreviated FPR), and gray policy success rates are percentages.
    Best and second-best results within each block are \textbf{bolded} and \underline{underlined}, respectively; shaded rows denote our default choices.
    Aligned consistency maintains high AUROC across action reductions. Temporal pooling remains policy dependent: Average performs best on the two $\pi$ policies, while Worst or Bottom gives lower FPR@95 on the other four policies.}
    \label{tab:latent_refinement_ablation}
    \footnotesize
    \setlength{\tabcolsep}{3pt}
    \renewcommand{\arraystretch}{1.35}
    \resizebox{\textwidth}{!}{%
    \begin{tabular}{@{}c@{\hspace{6pt}}l*{6}{cc}@{}}
    \toprule
     & \multirow{3}{*}{\small\textbf{Strategy}}
     & \multicolumn{8}{c}{\textbf{VLAs}}
     & \multicolumn{4}{c}{\textbf{WAMs}} \\
    \cmidrule(lr){3-10}\cmidrule(lr){11-14}
     &
     & \multicolumn{2}{c}{$\pi_0$-FAST~\cite{fast}}
     & \multicolumn{2}{c}{$\pi_{0.5}$~\cite{intelligence2025pi_}}
     & \multicolumn{2}{c}{X-VLA~\cite{zheng2026x}}
     & \multicolumn{2}{c}{SmolVLA~\cite{smolvla}}
     & \multicolumn{2}{c}{FastWAM~\cite{fastwam}}
     & \multicolumn{2}{c}{Cosmos~\cite{cosmospolicy}} \\
    \cmidrule(lr){3-4}\cmidrule(lr){5-6}\cmidrule(lr){7-8}
    \cmidrule(lr){9-10}\cmidrule(lr){11-12}\cmidrule(lr){13-14}
     &
     & {\scriptsize AUROC\,$\uparrow$} & {\scriptsize FPR\,$\downarrow$}
     & {\scriptsize AUROC\,$\uparrow$} & {\scriptsize FPR\,$\downarrow$}
     & {\scriptsize AUROC\,$\uparrow$} & {\scriptsize FPR\,$\downarrow$}
     & {\scriptsize AUROC\,$\uparrow$} & {\scriptsize FPR\,$\downarrow$}
     & {\scriptsize AUROC\,$\uparrow$} & {\scriptsize FPR\,$\downarrow$}
     & {\scriptsize AUROC\,$\uparrow$} & {\scriptsize FPR\,$\downarrow$} \\
    \midrule

    \multirow[c]{5}{*}{\rotatebox[origin=c]{90}{\scriptsize\bfseries Step-level Score}}
     & \textcolor{gray}{\scriptsize Success rate}
     & \multicolumn{2}{c}{\textcolor{gray}{\scriptsize 47.45}}
     & \multicolumn{2}{c}{\textcolor{gray}{\scriptsize 61.35}}
     & \multicolumn{2}{c}{\textcolor{gray}{\scriptsize 24.68}}
     & \multicolumn{2}{c}{\textcolor{gray}{\scriptsize 31.35}}
     & \multicolumn{2}{c}{\textcolor{gray}{\scriptsize 47.88}}
     & \multicolumn{2}{c}{\textcolor{gray}{\scriptsize 49.95}} \\

     & First action
     & \textbf{92.41} & 40.06
     & \textbf{94.77} & 34.86
     & 97.51 & 17.26
     & 98.43 & 7.65
     & 99.44 & \underline{0.72}
     & \underline{98.17} & \underline{10.29} \\

     & Last action
     & 91.73 & \underline{39.87}
     & 93.81 & \textbf{32.34}
     & 96.58 & 26.39
     & 97.17 & 20.43
     & 99.25 & 1.15
     & 97.44 & 10.54 \\

     & Average
     & 92.28 & 40.44
     & \underline{94.28} & 34.15
     & \textbf{98.21} & \textbf{5.71}
     & \underline{98.74} & \underline{7.28}
     & \underline{99.46} & \textbf{0.05}
     & \underline{98.17} & \textbf{6.29} \\

     & \cellcolor{gray!15}Least-consistent
     & \cellcolor{gray!15}\underline{92.30} & \cellcolor{gray!15}\textbf{38.53}
     & \cellcolor{gray!15}\textbf{94.77} & \cellcolor{gray!15}\underline{32.54}
     & \cellcolor{gray!15}\underline{97.64} & \cellcolor{gray!15}\underline{8.33}
     & \cellcolor{gray!15}\textbf{98.75} & \cellcolor{gray!15}\textbf{5.75}
     & \cellcolor{gray!15}\textbf{99.60} & \cellcolor{gray!15}\textbf{0.05}
     & \cellcolor{gray!15}\textbf{98.45} & \cellcolor{gray!15}\textbf{6.29} \\

    \midrule

    \multirow[c]{3}{*}{\rotatebox[origin=c]{90}{\scriptsize\bfseries\shortstack[c]{Aggregation}}}
     & Average
     & \textbf{92.92} & \textbf{31.54}
     & \textbf{96.73} & \textbf{20.12}
     & 97.56 & 18.79
     & 98.40 & 11.94
     & 98.96 & 5.66
     & 98.33 & 8.09 \\

     & \cellcolor{gray!15}Worst
     & \cellcolor{gray!15}92.30 & \cellcolor{gray!15}38.53
     & \cellcolor{gray!15}94.77 & \cellcolor{gray!15}32.54
     & \cellcolor{gray!15}\textbf{97.64} & \cellcolor{gray!15}\textbf{8.33}
     & \cellcolor{gray!15}\underline{98.75} & \cellcolor{gray!15}\underline{5.75}
     & \cellcolor{gray!15}\textbf{99.60} & \cellcolor{gray!15}\textbf{0.05}
     & \cellcolor{gray!15}\underline{98.45} & \cellcolor{gray!15}\underline{6.29} \\

     & Bottom
     & \underline{92.35} & \underline{38.20}
     & \underline{95.04} & \underline{32.15}
     & \underline{97.62} & \underline{9.53}
     & \textbf{98.79} & \textbf{4.84}
     & \underline{99.56} & \underline{0.10}
     & \textbf{98.58} & \textbf{6.19} \\

    \bottomrule
    \end{tabular}%
    }
\end{table*}

\begin{figure*}[t]
  \centering
  \includegraphics[width=\textwidth]{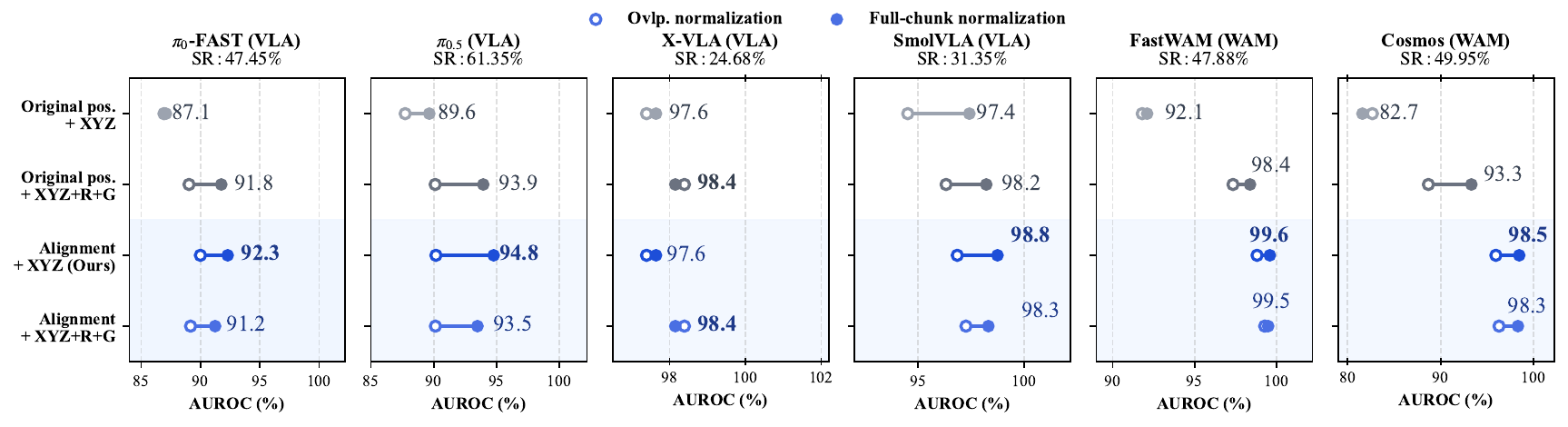}
    \caption{{\textbf{Effects of alignment, action components, and normalization on step-level action consistency for diffusion- or flow-based policies on LIBERO-Reflect.}
}The six panels show five diffusion- or flow-based policies and autoregressive $\pi_0$-FAST, which also predicts action chunks. SR denotes policy success rate.
Eight configurations combine reconstructed positions (\textit{Original pos.}) or corresponding motion increments (\textit{Remove gap}, blue), translation alone (\textit{XYZ}) or with rotation and gripper (\textit{XYZ+R+G}), and overlapping-prefix (\textit{Ovlp.}, hollow circles) or full-chunk (\textit{Full}, solid circles) normalization.
As in Sec.~\ref{sec:method_behavioral}, normalization uses $L=H-R$ or $L=H$ to estimate the range; both score the same overlap.
Right-hand values give the higher AUROC in each hollow--solid pair (percent, $\uparrow$). These comparisons show that AUROC generally improves with increment alignment and full-chunk normalization, whereas the benefit of adding rotation and gripper signals varies across policies.}
  \label{fig:alignment_components_comparison}
\end{figure*}

\subsection{Experimental Setup}
\label{sec:exp_setup}

\paragraph{Benchmarks.}
We evaluate on two large-scale benchmarks: LIBERO-Reflect~\cite{mae} and LIBERO-Plus~\cite{fei2025libero}. \underline{LIBERO-Reflect} covers four LIBERO~\cite{liu2023libero} task suites, each comprising ten tasks that vary in object layout (Spatial), target object (Object), or task goal (Goal), or involve long-horizon execution (Long). Each task is evaluated from $50$ different initial states under both standard and challenging settings, yielding $4{,}000$ episodes per policy. \underline{LIBERO-Plus} perturbs LIBERO across seven dimensions (viewpoint, initial state, language, lighting, background, sensor noise, and layout), comprising $10{,}030$ official episodes totally.

\paragraph{Policies.}
We evaluate \emph{autoregressive policies} (OpenVLA~\cite{kim2024openvla}, StarVLA-FAST~\cite{starvla}, and $\pi_0$-FAST~\cite{fast}) and \emph{diffusion- or flow-based policies} ($\pi_{0.5}$~\cite{intelligence2025pi_}, X-VLA~\cite{zheng2026x}, SmolVLA~\cite{smolvla}, FastWAM~\cite{fastwam}, and Cosmos Policy~\cite{cosmospolicy}), which predict discrete action tokens and continuous action chunks, respectively.
Action-chunk consistency also applies to $\pi_0$-FAST and StarVLA-FAST, which decode tokens into action chunks.
\paragraph{Evaluation metrics.}

With task success as the positive class, we report the Area Under the ROC Curve (AUROC), Area Under the Precision-Recall Curve (AUPR), and False Positive Rate at 95\% True Positive Rate (FPR@95), all expressed as percentages. All metrics range from 0 to 100\%, with higher AUROC and AUPR and lower FPR@95 indicating better performance.

\begin{table*}[t]
\centering

\caption{\textbf{Trajectory-level reliability comparison on LIBERO-Reflect and LIBERO-Plus.}
We compare learned and consistency-based baselines with intrinsic scores from autoregressive $\pi_0$-FAST and flow-based $\pi_{0.5}$.
Entropy and Prob use action-token confidence (Sec.~\ref{sec:method_predictive}); Consistency uses overlapping action predictions (Sec.~\ref{sec:method_behavioral}), followed by temporal pooling (Sec.~\ref{sec:method_temporal}).
AUROC ($\uparrow$) and FPR@95 ($\downarrow$) are percentages, with success as the positive class.
Average is the two-benchmark mean; a dash indicates unavailable token confidence. Best and second-best results are \textbf{bolded} and \underline{underlined}, respectively.
}
\label{main_result}
\renewcommand{\arraystretch}{1.1}
\setlength{\tabcolsep}{5pt}
\resizebox{\textwidth}{!}{
\begin{tabular}{lll*{6}{c}}
\toprule
\multirow{2}{*}{Benchmark}
 & \multirow{2}{*}{Model}
 & \multirow{2}{*}{Metric}
 & \multirow{2}{*}[-0.6em]{\shortstack{SAFE-LSTM\\\cite{gu2025safe}}}
 & \multirow{2}{*}[-0.6em]{\shortstack{Hide-and-Seek\\\cite{hideandseek}}}
 & \multirow{2}{*}[-0.6em]{\shortstack{VLA-FAIL\\\cite{seligmann2026vlafail}}}
 & \multicolumn{3}{c}{Ours} \\
\cmidrule(lr){7-9}
\multicolumn{6}{c}{}
 & Entropy & Prob & Consistency \\
\midrule

\multirow{4}{*}{LIBERO-Reflect}
 & \multirow{2}{*}{$\pi_{0}\text{-}\mathrm{FAST}$~\cite{fast}}
 & AUROC$\uparrow$
 & 78.21 & 80.33 & \underline{84.50}
 & 81.17 & 81.15 & \textbf{92.30} \\
 & & FPR@95$\downarrow$
 & 46.47 & \textbf{21.86} & 50.35
 & 46.67 & 54.48 & \underline{38.53} \\

 & \multirow{2}{*}{$\pi_{0.5}$~\cite{intelligence2025pi_}}
 & AUROC$\uparrow$
 & 74.71 & \underline{91.28} & 84.45
 & -- & -- & \textbf{94.77} \\
 & & FPR@95$\downarrow$
 & 44.05 & \textbf{25.46} & 59.18
 & -- & -- & \underline{32.54} \\

\midrule

\multirow{4}{*}{LIBERO-Plus}
 & \multirow{2}{*}{$\pi_{0}\text{-}\mathrm{FAST}$~\cite{fast}}
 & AUROC$\uparrow$
 & 92.52 & 94.45 & 90.67
 & \underline{95.06} & 92.18 & \textbf{98.41} \\
 & & FPR@95$\downarrow$
 & 18.92 & \underline{12.90} & 38.21
 & 17.24 & 30.17 & \textbf{7.92} \\

 & \multirow{2}{*}{$\pi_{0.5}$~\cite{intelligence2025pi_}}
 & AUROC$\uparrow$
 & 78.06 & 91.74 & \underline{91.79}
 & -- & -- & \textbf{97.20} \\
 & & FPR@95$\downarrow$
 & 50.71 & \underline{20.93} & 36.02
 & -- & -- & \textbf{16.07} \\

\midrule

\multirow{4}{*}{Average}
 & \multirow{2}{*}{$\pi_{0}\text{-}\mathrm{FAST}$~\cite{fast}}
 & AUROC$\uparrow$
 & 85.37 & 87.39 & 87.59
 & \underline{88.11} & 86.68 & \textbf{95.36} \\
 & & FPR@95$\downarrow$
 & 32.70 & \textbf{17.38} & 44.28
 & 35.86 & 38.42 & \underline{23.23} \\

 & \multirow{2}{*}{$\pi_{0.5}$~\cite{intelligence2025pi_}}
 & AUROC$\uparrow$
 & 76.39 & \underline{91.51} & 88.12
 & -- & -- & \textbf{95.99} \\
 & & FPR@95$\downarrow$
 & 47.38 & \underline{23.20} & 47.60
 & -- & -- & \textbf{24.31} \\

\bottomrule
\end{tabular}
}
\end{table*}

\subsection{Key Observations}
\label{sec:key_observations}
\paragraph{Least-confident token reduction makes step-level action confidence more discriminative in autoregressive policies.}
Table~\ref{tab:latent_readout_ablation} (top) compares the four token-level reductions in Sec.~\ref{sec:method_predictive} across three autoregressive policies, with temporal aggregation fixed to \textit{Worst}.
Under probability-based confidence, \textit{Least-confident} reduction ($S_t^{\mathrm{least}}$) achieves the highest AUROC on all three policies, consistently outperforming sequence-wide \textit{Average} and single-position probing (\textit{First} or \textit{Last token}).
Under entropy-based confidence, \textit{Least-confident} likewise achieves the best performance on OpenVLA (82.27\%) while remaining highly competitive on $\pi_0$-FAST (81.17\%) and StarVLA-FAST (84.39\%). These results show that retaining the most uncertain action token avoids diluting localized uncertainty across the sequence and provides a more reliable step-level confidence signal across three autoregressive policies.
\paragraph{Increment alignment and full-chunk normalization improve step-level consistency scoring for diffusion- or flow-based policies.}
Increment alignment removes reference-position offsets, raising \textit{XYZ} AUROC except on X-VLA, which directly predicts absolute positions (Fig.~\ref{fig:alignment_components_comparison}), while full-chunk normalization improves most policies.
With both fixed, all four action reductions achieve at least 91.73\% AUROC (Table~\ref{tab:latent_refinement_ablation}, top).
Among them, \textit{Least-consistent} achieves the lowest FPR@95 on several policies while maintaining competitive AUROC.

\paragraph{Window-based trajectory-level aggregation preserves low-confidence evidence that averaging can dilute.}
The bottom blocks of Tables~\ref{tab:latent_readout_ablation} and~\ref{tab:latent_refinement_ablation} compare the trajectory-level aggregation in Sec.~\ref{sec:method_temporal} with step-level reduction fixed to \textit{Least-confident} and \textit{Least-consistent}.
For step-level action confidence (Table~\ref{tab:latent_readout_ablation}), \textit{Worst}-window pooling achieves the highest AUROC for every policy and confidence signal.
For step-level action consistency (Table~\ref{tab:latent_refinement_ablation}), all three aggregations maintain high AUROC.
Trajectory \textit{Average} performs best on $\pi_0$-FAST and $\pi_{0.5}$, whereas window-based \textit{Worst} or \textit{Bottom} pooling lowers FPR@95 on the other four policies.
These comparisons indicate that windowed pooling is critical for preserving low-confidence intervals in token predictions and reduces false successes for consistency on most chunk-generating policies.
\begin{table}[t]
\centering
\caption{\textbf{Online runtime monitoring comparison with existing methods on LIBERO-Reflect.}
Our monitors apply Worst to observed execution prefixes (Sec.~\ref{sec:method_temporal}), predicting failure when confidence falls below the threshold.
All methods share train/val/test splits across three seeds.
Detectors and VLA-FAIL~\cite{seligmann2026vlafail} reference statistics are fitted on training data; thresholds are calibrated on successful validation trajectories following~\cite{hideandseek}.
We report mean  balanced accuracy (bACC) and time-weighted accuracy (TWA) in \% with failure as the positive class.
A dash indicates unavailable token confidence; best and second-best are \textbf{bolded} and \underline{underlined}.}
\label{tab:runtime_hns_fixed_threshold_sensitivity}
\small
\setlength{\tabcolsep}{3pt}
\renewcommand{\arraystretch}{1.15}

\begin{tabular*}{\columnwidth}{@{\extracolsep{\fill}}l*{4}{c}@{}}
\toprule
\multirow{2}{*}{Method}
 & \multicolumn{2}{c}{$\pi_0$-FAST~\cite{fast}}
 & \multicolumn{2}{c}{$\pi_{0.5}$~\cite{intelligence2025pi_}} \\
\cmidrule(lr){2-3}\cmidrule(lr){4-5}
 & bACC$\uparrow$ & TWA$\uparrow$
 & bACC$\uparrow$ & TWA$\uparrow$ \\
\midrule

SAFE-LSTM~\cite{gu2025safe}
 & 62.30 & 53.73
 & 60.51 & 56.14 \\

Hide-and-Seek~\cite{hideandseek}
 & \underline{72.40} & 57.63
 & \underline{81.99} & \underline{59.41} \\

VLA-FAIL~\cite{seligmann2026vlafail}
 & 65.18 & 53.26
 & 66.81 & 54.28 \\

\midrule

Ours (Entropy)
 & 70.72 & \underline{60.36}
 & -- & -- \\

Ours (Consistency)
 & \textbf{75.35} & \textbf{63.27}
 & \textbf{82.01} & \textbf{65.61} \\

\bottomrule
\end{tabular*}
\end{table}
\begin{figure*}[t]
\centering
\includegraphics[width=\textwidth]{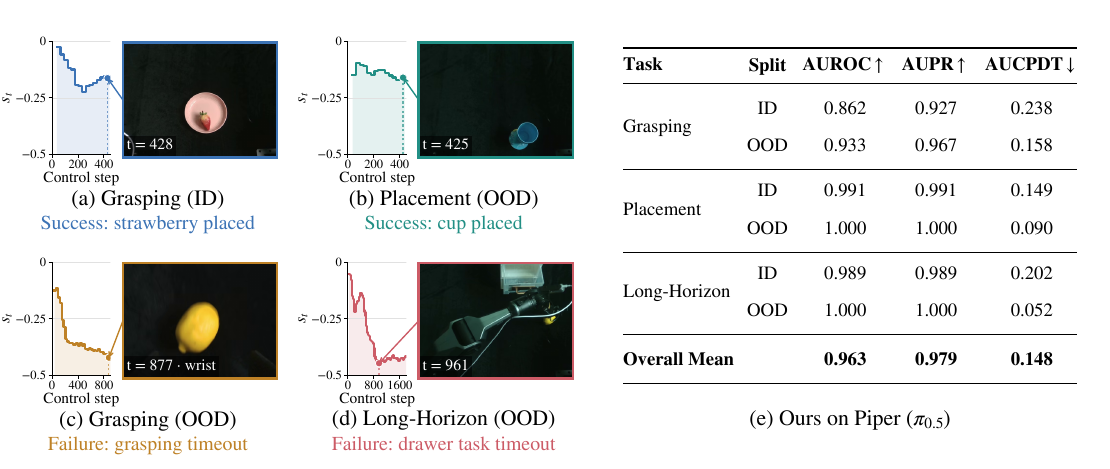}

\caption{\textbf{Real-world reliability assessment on an AgileX Piper~\cite{agilex_piper} arm with $\pi_{0.5}$.}
\textbf{(a--d)} Camera frames and inference-step consistency confidence ($s_t$ in the plots, corresponding to $S_t$ in Sec.~\ref{sec:method_behavioral}); higher indicates greater agreement.
Cool/warm curves denote successful/failed rollouts; markers identify minimum-confidence frames in failed examples.
\textbf{(e)} Results across 200 rollouts and three tasks with ID/OOD objects, using Worst temporal pooling (Sec.~\ref{sec:method_temporal}).
Metrics use a 0--1 scale: AUROC/AUPR $\uparrow$ and AUCPDT $\downarrow$.
}

\label{fig:real_world_piper}
\end{figure*}

\paragraph{Real-world manipulation.}
We evaluate $\pi_{0.5}$~\cite{intelligence2025pi_} on an AgileX Piper arm ($30$\,Hz; top and wrist cameras) using 200 rollouts across one long-horizon cabinet task and two tabletop placement tasks with ID/OOD objects.
Figure~\ref{fig:real_world_piper}a--d shows step-level consistency traces for successful and failed executions.
With \textit{Worst} pooling, mean AUROC, AUPR, and AUCPDT reach $0.963$, $0.979$, and $0.148$, respectively (Fig.~\ref{fig:real_world_piper}e), supporting the transfer of intrinsic consistency scores to real-world physical  manipulation.

\subsection{Comparison with Existing Methods}

\paragraph{Comparison with existing evaluators.}
Table~\ref{main_result} compares our scores with SAFE-LSTM~\cite{gu2025safe} and Hide-and-Seek~\cite{hideandseek}, which require detector training on labeled rollouts, and training-free VLA-FAIL~\cite{seligmann2026vlafail}.
Our action-consistency score achieves the highest AUROC across both benchmarks and policies, averaging $95.36$\% on $\pi_0$-FAST and $95.99$\% on $\pi_{0.5}$, without auxiliary detector training or additional policy inference.
It surpasses VLA-FAIL in both AUROC and FPR@95 in every setting using consistency alone, whereas VLA-FAIL combines consistency with feature novelty.
It also achieves the lowest FPR@95 on LIBERO-Plus; Hide-and-Seek retains lower FPR@95 on LIBERO-Reflect.
Token entropy likewise exceeds all compared baselines in AUROC on LIBERO-Plus with $\pi_0$-FAST.
Together with the score distributions in Fig.~\ref{fig:libero_plus_scores}, these results show that intrinsic policy predictions can support reliability assessment competitive with both learned and training-free evaluators.

\paragraph{Online Monitoring.}
While complete-trajectory assessment evaluates reliability after execution, practical deployment requires identifying failure risk early enough to enable intervention. We therefore investigate whether intrinsic confidence scores can provide early warning of task failure using only information available during execution. We follow the online evaluation protocol of~\cite{hideandseek} on LIBERO-Reflect and compare our entropy-based and action-consistency scores with Safe-LSTM and Hide-and-Seek. We calibrate each method's threshold~\cite{hideandseek} via conformal prediction~\cite{angelopoulos2023conformal} using only successful validation trajectories from LIBERO-Reflect. All scores are oriented such that larger values indicate higher confidence, and the monitor raises a failure warning when the score falls below its threshold. We evaluate these warnings against the final task outcomes using balanced accuracy (bACC) and time-weighted accuracy (TWA), assessing both failure detection performance and the timing of warnings.
Table~\ref{tab:runtime_hns_fixed_threshold_sensitivity} shows that action consistency achieves the highest bACC and TWA among the compared methods on both $\pi_0$-FAST and $\pi_{0.5}$. These results suggest that action consistency provides useful reliability information during execution, extending its applicability beyond complete-trajectory assessment.

\section{Conclusion}
\label{sec:conclusion}
We ask whether conventional scoring underestimates how much embodied models reveal about their own execution reliability.
By comparing scoring choices on identical recorded executions, we show that action predictions contain reliability evidence that can be obscured by token averaging, reference-position offsets, and temporal pooling.
Our analyses identify how action-focused confidence, aligned and normalized action-chunk consistency, and temporal aggregation recover this evidence from the same predictions without changing policy behavior.
Across LIBERO-Reflect, LIBERO-Plus, and physical manipulation, the resulting scores distinguish successful from failed trajectories and support online monitoring without auxiliary detector training or additional policy inference.
These findings show that intrinsic self-evaluation can be stronger than conventional scoring suggests.

\noindent\textit{Limitations and future work.}
Our study assesses reliability without using the scores to change robot behavior. A promising step is to use intrinsic confidence to decide when the robot should verify progress, revise its plan, or attempt recovery. This requires identifying which warnings warrant intervention, with the goal of preventing failures while avoiding unnecessary interruptions to successful execution.

\section*{LLM Usage Statement}
ChatGPT was used to provide manuscript feedback and assist with editing author-written text, reviewing related work and citations, developing code, and planning, conducting, and analyzing experiments. Its role was limited to supporting the authors. AI tools were not used to create figures or visual materials, generate or annotate data, or originate research ideas, hypotheses, claims, or conclusions. The authors take full responsibility for the submitted work.

{
    \small
    \urlstyle{same}
    \hyphenation{documentation}
    \spaceskip=0.28em plus 0.10em minus 0.07em
    \renewcommand{\backref}[1]{\unskip\unskip\nobreak\hspace{0.36em}\mbox{#1}}
    \bibliographystyle{ieeenat_fullname}
    \bibliography{main}

@article{kim2024openvla,
  title={Openvla: An open-source vision-language-action model},
  author={Kim, Moo Jin and Pertsch, Karl and Karamcheti, Siddharth and Xiao, Ted and Balakrishna, Ashwin and Nair, Suraj and Rafailov, Rafael and Foster, Ethan and Lam, Grace and Sanketi, Pannag and others},
  journal={arXiv preprint arXiv:2406.09246},
  year={2024}
}

@inproceedings{fast,
  title     = {{FAST}: Efficient Action Tokenization for Vision-Language-Action Models},
  author    = {Pertsch, Karl and Stachowicz, Kyle and Ichter, Brian
               and Driess, Danny and Nair, Suraj and Vuong, Quan
               and Mees, Oier and Finn, Chelsea and Levine, Sergey},
  booktitle = {Proceedings of Robotics: Science and Systems},
  year      = {2025},
  doi       = {10.15607/RSS.2025.XXI.012},
  url       = {https://roboticsproceedings.org/rss21/p012.html}
}

@misc{starvla,
  title         = {{StarVLA}: A Lego-like Codebase for Vision-Language-Action Model Developing},
  author        = {{StarVLA Community}},
  howpublished  = {arXiv preprint arXiv:2604.05014},
  year          = {2026},
  eprint        = {2604.05014},
  archivePrefix = {arXiv},
  primaryClass  = {cs.RO},
  url           = {https://arxiv.org/abs/2604.05014}
}

@article{intelligence2025pi_,
  title   = {{$\pi_{0.5}$}: A Vision-Language-Action Model with Open-World Generalization},
  author  = {{Physical Intelligence} and Black, Kevin and Brown, Noah
             and Darpinian, James and Dhabalia, Karan and Driess, Danny
             and Esmail, Adnan and Equi, Michael and Finn, Chelsea
             and Fusai, Niccolo and others},
  journal = {arXiv preprint arXiv:2504.16054},
  year    = {2025}
}

@inproceedings{zheng2026x,
  title={X-vla: Soft-prompted transformer as scalable cross-embodiment vision-language-action model},
  author={Zheng, Jinliang and Li, Jianxiong and Wang, Zhihao and Liu, Dongxiu and Kang, Xirui and Feng, Yuchun and Zheng, Yinan and Zou, Jiayin and Chen, Yilun and Zeng, Jia and others},
  booktitle={International Conference on Learning Representations},
  volume={2026},
  pages={60580--60606},
  year={2026}
}

@misc{smolvla,
  title         = {{SmolVLA}: A Vision-Language-Action Model for Affordable and Efficient Robotics},
  author        = {Mustafa Shukor and Dana Aubakirova and Francesco Capuano
                   and Pepijn Kooijmans and Steven Palma and Adil Zouitine
                   and Michel Aractingi and Caroline Pascal and Martino Russi
                   and Andres Marafioti and Simon Alibert and Matthieu Cord
                   and Thomas Wolf and Remi Cadene},
  howpublished  = {arXiv preprint arXiv:2506.01844},
  year          = {2025},
  eprint        = {2506.01844},
  archivePrefix = {arXiv},
  primaryClass  = {cs.LG},
  url           = {https://arxiv.org/abs/2506.01844}
}

@inproceedings{fastwam,
  title     = {{Fast-WAM}: Do World Action Models Need Test-time Future Imagination?},
  author    = {Yuan, Tianyuan and Dong, Zibin and Liu, Yicheng and Zhao, Hang},
  booktitle = {Advances in Neural Information Processing Systems},
  year      = {2026},
  note      = {To appear},
  url       = {https://neurips.cc/virtual/2026/poster/149922}
}

@inproceedings{cosmospolicy,
  title     = {{Cosmos Policy}: Fine-Tuning Video Models for Visuomotor Control and Planning},
  author    = {Kim, Moo Jin and Gao, Yihuai and Lin, Tsung-Yi
               and Lin, Yen-Chen and Ge, Yunhao and Lam, Grace
               and Liang, Percy and Song, Shuran and Liu, Ming-Yu
               and Finn, Chelsea and Gu, Jinwei},
  booktitle = {International Conference on Learning Representations},
  pages     = {71531--71552},
  year      = {2026},
  url       = {https://proceedings.iclr.cc/paper_files/paper/2026/hash/748becc400a57c0e31cfe6a2e7951467-Abstract-Conference.html}
}

@inproceedings{hideandseek,
  title     = {Hide-and-Seek in Trajectories: Discovering Failure Signals for {VLA} Runtime Monitoring},
  author    = {Park, Seongheon and Li, Wendi and Oh, Changdae
               and Yeh, Samuel and Kira, Zsolt and Hagenow, Michael
               and Li, Sharon},
  booktitle = {Advances in Neural Information Processing Systems},
  year      = {2026},
  note      = {To appear},
  url       = {https://neurips.cc/virtual/2026/poster/150396}
}

@misc{mae,
  title         = {{MAE} I Trust Myself? Self-Evaluating {VLA} Action Generation with Markov Attention Entropy},
  author        = {Aniri and {Chen Yilin} and Jinhe Bi and Zengjie Jin
                   and Yujun Wang and Yijun Tian and Volker Tresp
                   and Fei Shen and Tat-Seng Chua and Yunpu Ma},
  howpublished  = {arXiv preprint arXiv:2608.16697},
  year          = {2026},
  eprint        = {2608.16697},
  archivePrefix = {arXiv},
  primaryClass  = {cs.AI},
  url           = {https://arxiv.org/abs/2608.16697}
}

@inproceedings{fiper,
  author    = {R{\"o}mer, Ralf and Kobras, Adrian and Worbis, Luca and
               Schoellig, Angela},
  title     = {Failure Prediction at Runtime for Generative Robot Policies},
  booktitle = {Advances in Neural Information Processing Systems},
  volume    = {38},
  pages     = {7631--7670},
  year      = {2025},
  doi       = {10.52202/085713-0260},
  url       = {https://proceedings.neurips.cc/paper_files/paper/2025/hash/0b7cb3b8cc44e652761245537027db44-Abstract-Conference.html}
}

@article{intelligence2025pi,
  title = {{$\pi^{*}_{0.6}$: A VLA That Learns from Experience}},
  author={Intelligence, Physical and Amin, Ali and Aniceto, Raichelle and Balakrishna, Ashwin and Black, Kevin and Conley, Ken and Connors, Grace and Darpinian, James and Dhabalia, Karan and DiCarlo, Jared and others},
  journal={arXiv preprint arXiv:2511.14759},
  year={2025}
}

@article{liu2023libero,
  title={Libero: Benchmarking knowledge transfer for lifelong robot learning},
  author={Liu, Bo and Zhu, Yifeng and Gao, Chongkai and Feng, Yihao and Liu, Qiang and Zhu, Yuke and Stone, Peter},
  journal={Advances in Neural Information Processing Systems},
  volume={36},
  pages={44776--44791},
  year={2023}
}

@article{fei2025libero,
  title={Libero-plus: In-depth robustness analysis of vision-language-action models},
  author={Fei, Senyu and Wang, Siyin and Shi, Junhao and Dai, Zihao and Cai, Jikun and Qian, Pengfang and Ji, Li and He, Xinzhe and Zhang, Shiduo and Fei, Zhaoye and others},
  journal={arXiv preprint arXiv:2510.13626},
  year={2025}
}

@article{zhou2025libero,
  title={Libero-pro: Towards robust and fair evaluation of vision-language-action models beyond memorization},
  author={Zhou, Xueyang and Xu, Yangming and Tie, Guiyao and Chen, Yongchao and Zhang, Guowen and Chu, Duanfeng and Zhou, Pan and Sun, Lichao},
  journal={arXiv preprint arXiv:2510.03827},
  year={2025}
}

@article{chen2026robodojo,
  title={RoboDojo: A unified sim-and-real benchmark for comprehensive evaluation of generalist robot~manipulation~policies},
  author={Chen, Tianxing and Chen, Yue and Li, Zixuan and Tang, Junyuan and Su, Kailun and Lu, Haoran and Wan, Weijie and Chen, Baijun and Liu, Songling and Yan, Haowen and others},
  journal={arXiv preprint arXiv:2607.04434},
  year={2026}
}

@inproceedings{li2025simpler,
  title={Evaluating Real-World Robot Manipulation Policies in Simulation},
  author={Li, Xuanlin and Hsu, Kyle and Gu, Jiayuan and Mees, Oier and Pertsch, Karl and Walke, Homer Rich and Fu, Chuyuan and Lunawat, Ishikaa and Sieh, Isabel and Kirmani, Sean and Levine, Sergey and Wu, Jiajun and Finn, Chelsea and Su, Hao and Vuong, Quan and Xiao, Ted},
  booktitle={Proceedings of The 8th Conference on Robot Learning},
  series={Proceedings of Machine Learning Research},
  volume={270},
  pages={3705--3728},
  publisher={PMLR},
  year={2025},
  url={https://proceedings.mlr.press/v270/li25c.html}
}

@inproceedings{gu2025safe,
  title={{SAFE}: Multitask Failure Detection for Vision-Language-Action Models},
  author={Gu, Qiao and Ju, Yuanliang and Sun, Shengxiang and Gilitschenski, Igor and Nishimura, Haruki and Itkina, Masha and Shkurti, Florian},
  booktitle={Advances in Neural Information Processing Systems},
  year={2025}
}

@article{seligmann2026vlafail,
  title={{VLA-FAIL}: Efficient Task Failure Detection for Finetuned Vision-Language-Action Models},
  author={Seligmann, Florian and Gospodinov, Emiliyan and Dincer, Enes Ulas and Neumann, Gerhard},
  journal={arXiv preprint arXiv:2606.21386},
  year={2026},
  url={https://arxiv.org/abs/2606.21386}
}

@article{romer2026vfd,
  title = {Uncertainty Quantification for Flow-Based~Generalist Robot Policies},
  author = {R{\"o}mer, Ralf and Seeliger, Maximilian and Liu, Saida and Sturgis, Ben and Bagatella, Marco and Marta, Daniel and Krause, Andreas and Schoellig, Angela P.},
  journal = {arXiv preprint arXiv:2606.18043},
  year = {2026},
  url = {https://arxiv.org/abs/2606.18043}
}

@article{lee2026pfd,
  title = {Perturbation-Based Epistemic Uncertainty for Failure Detection in Vision-Language-Action Models},
  author = {Lee, Yousung and Har, Dongsoo},
  journal = {arXiv preprint arXiv:2606.20754},
  year = {2026},
  url = {https://arxiv.org/abs/2606.20754}
}

@article{liu2026reap,
 title={ReAP: From Visual Failure Recognition to Action-Conditioned Risk Prediction for Runtime Failure Monitoring},
 author={Liu, Jingyuan and Qing, Yunpeng and Wei, Changxu and Hou, Zhi},
 journal={arXiv preprint arXiv:2610.16309},
 year={2026},
 url={https://arxiv.org/abs/2610.16309}
}

@article{rogers2026dovlas,
 title={Do VLAs Know They Will Fail? Interpretable Success and Failure Patterns in Physical AI Systems},
 author={Rogers, Christian A. and Lin, Qian and Brown, Daniel S.},
 journal={arXiv preprint arXiv:2610.32208},
 year={2026},
 url={https://arxiv.org/abs/2610.32208}
}

@article{huang2025look,
  title={Look before you leap: An exploratory study of uncertainty analysis for large language models},
  author={Huang, Yuheng and Song, Jiayang and Wang, Zhijie and Zhao, Shengming and Chen, Huaming and Juefei-Xu, Felix and Ma, Lei},
  journal={IEEE Transactions on Software Engineering},
  volume={51},
  number={2},
  pages={413--429},
  year={2025},
  publisher={IEEE}
}

@misc{agilex_piper,
  author       = {{AgileX Robotics}},
  title        = {{PiPER Robotic Arm}},
  howpublished = {\url{https://global.agilex.ai/pages/agilex-robotics-document-center}},
  note         = {Official product documentation},
  year         = {2026}
}

@article{fang2026emerge,
  title={Emerge-policy: A robot mind emerges beyond a single policy},
  author={Fang, Zhirui and Yu, Qingchi and Chen, Ziyang and Li, Longfei and Ma, Haoran and Zhou, Keru and Xu, Xinrun and Va, Samith and Hu, Yuxuan and Song, Peixuan and others},
  journal={arXiv preprint arXiv:2608.29896},
  year={2026}
}

@article{angelopoulos2023conformal,
  title={Conformal prediction: A gentle introduction},
  author={Angelopoulos, Anastasios N and Bates, Stephen},
  journal={Foundations and Trends in Machine Learning},
  volume={16},
  number={4},
  pages={494--591},
  year={2023},
  publisher={Emerald Publishing Limited}
}

@inproceedings{tu2025ranked,
  author    = {Tu, Weijie and Deng, Weijian and Campbell, Dylan and Yao, Yu and Zheng, Jiyang and Gedeon, Tom and Liu, Tongliang},
  title     = {Ranked from Within: Ranking Large Multimodal Models Without Labels},
  booktitle = {Proceedings of the 42nd International Conference on Machine Learning},
  series    = {Proceedings of Machine Learning Research},
  volume    = {267},
  pages     = {60362--60384},
  year      = {2025},
  publisher = {PMLR},
  url       = {https://proceedings.mlr.press/v267/tu25a.html}
}
}

\clearpage
\maketitlesupplementary
\appendix

\makeatletter
\setlength{\@fptop}{0pt}
\setlength{\@fpbot}{0pt plus 1fil}
\setlength{\@dblfptop}{0pt}
\setlength{\@dblfpbot}{0pt plus 1fil}
\makeatother
We provide experimental and implementation details in Sec.~\ref{sec:exp_details}, including benchmark specifications, physical robot setups, policy configurations, and evaluation protocols. Section~\ref{sec:add_results} presents additional results and ablations that evaluate the effectiveness of the rectified intrinsic scores.

\section{Experimental and Implementation Details}
\label{sec:exp_details}

\subsection{Simulation and Real-World Benchmarks}
\label{subsec:benchmarks_realworld}

\paragraph{Simulation benchmarks.} We evaluate two simulation benchmarks, LIBERO-Reflect~\cite{mae} and LIBERO-Plus~\cite{fei2025libero}.
\begin{itemize}
    \item \textbf{LIBERO-Reflect} comprises ten manipulation tasks in each of four suites: \textit{Spatial}, \textit{Object}, \textit{Goal}, and \textit{Long} (LIBERO-10). We evaluate each task from the same 50 initial states under both standard and challenging swap conditions, yielding 2,000 rollouts per condition (4,000 total episodes per policy). An episode terminates upon task completion or upon reaching the suite horizon limit (220, 280, 300, and 520 control steps for Spatial, Object, Goal, and Long, respectively).
    \item \textbf{LIBERO-Plus} perturbs the four LIBERO suites across seven dimensions: camera viewpoint, initial state, language instruction, lighting, background texture, sensor noise, and scene layout. The four suites contribute 2,402, 2,518, 2,591, and 2,519 official instances, respectively, totaling 10,030 evaluation episodes per policy.
\end{itemize}
\begin{table}[t]
\centering
\caption{\textbf{Task and split descriptions for real-world manipulation experiments on the AgileX Piper robotic arm (200 rollouts total).} \textbf{S/F} denotes the number of successful and failed episodes collected under each condition.}
\label{tab:realworld_tasks}
\footnotesize
\setlength{\tabcolsep}{4pt}
\begin{tabular}{@{}llcp{0.52\linewidth}@{}}
\toprule
\textbf{Task} & \textbf{Split} & \textbf{S/F} & \textbf{Description} \\
\midrule
Grasping & ID & 15/15 & Grasp a seen strawberry and place it onto a plate within 30~s. \\
\addlinespace[2pt]
 & OOD & 15/15 & Grasp a novel-shaped, unseen lemon and place it on the plate within 30~s. \\
\midrule
Placement & ID & 15/15 & Pick up a familiar cup and place it onto a target coaster within 30~s. \\
\addlinespace[2pt]
 & OOD & 15/15 & Pick up an unseen cup and place it onto a coaster within 30~s. \\
\midrule
Long-Horizon & ID & 24/26 & Five-stage cabinet task: open top drawer, place strawberry inside, close drawer, place pink plate on cabinet, and set pear on plate within 60~s.  \\
\addlinespace[2pt]
 & OOD & 15/15 & Multi-stage drawer task: grasp an unseen lemon, put it in the open drawer, and close it within 60~s. \\
\bottomrule
\end{tabular}
\end{table}
\paragraph{Real-world manipulation setup.} Beyond simulation, we evaluate two task-specific $\pi_{0.5}$~\cite{intelligence2025pi_} checkpoints on a physical 6-DoF AgileX Piper robotic arm~\cite{agilex_piper} equipped with overhead and wrist RGB cameras. The robot is controlled via 7-D commands (6 joint angles and 1 gripper dimension) at 30~Hz with a prediction chunk size of $H=10$. We align successive chunks using the actual number of executed actions before replanning (typically $R=5$, leaving $H-R=5$ overlapping steps). Specifically, we map the predicted 6-DoF joint trajectories in each chunk to 3-D end-effector positions via forward kinematics before computing the XYZ translation consistency score in Sec.~\ref{sec:method_behavioral}. Table~\ref{tab:realworld_tasks} summarizes the three tasks and their in-distribution (ID) and out-of-distribution (OOD) conditions. We collect 200 rollouts in total, with 99 successes and 101 failures.
\begin{table*}[t]
\centering
\caption{\textbf{Summary of the evaluated embodied policies, action-generation schedules, and rollout outcomes.} At each inference step $t$, a policy predicts a chunk of $H$ future actions and executes $R$ control steps before replanning, yielding $H-R$ overlapping steps for consistency evaluation. Temporal pooling uses a sliding window of $\tau$ executed control steps. The \textbf{LIBERO-Reflect} and \textbf{LIBERO-Plus} columns report the number of \textit{successful / failed (S/F)} episodes collected for each policy (out of 4,000 total rollouts on LIBERO-Reflect and 10,030 on LIBERO-Plus), which serve as the fixed execution cohorts for evaluating reliability scores.}
\label{tab:policy_configs}
\footnotesize
\setlength{\tabcolsep}{0pt}
\begin{tabular*}{\textwidth}{@{\extracolsep{\fill}}lllcccccc@{}}
\toprule
\textbf{Policy} & \textbf{Paradigm} & \textbf{Action Output} & \textbf{Chunk ($H$)} & \textbf{Exec.\ ($R$)} & \textbf{Overlap} & \textbf{Window ($\tau$)} & \textbf{LIBERO-Reflect (S/F)} & \textbf{LIBERO-Plus (S/F)} \\
\midrule
OpenVLA~\cite{kim2024openvla} & Autoregressive & Single-step tokens & 1 & 1 & 0 & 10 & 1,384 / 2,616 & 1,893 / 8,137 \\
StarVLA-FAST~\cite{starvla} & Autoregressive & Chunk tokens & 8 & 8 & 0 & 10 & 1,828 / 2,172 & 4,837 / 5,193 \\
$\pi_0$-FAST~\cite{fast} & Autoregressive & Chunk tokens & 10 & 5 & 5 & 10 & 1,898 / 2,102 & 6,356 / 3,674 \\
\midrule
$\pi_{0.5}$~\cite{intelligence2025pi_} & Flow-based & Continuous chunk & 10 & 5 & 5 & 10 & 2,454 / 1,546 & 8,449 / 1,581 \\
X-VLA~\cite{zheng2026x} & Flow-based & Continuous chunk & 30 & 15 & 15 & 30 & 987 / 3,013 & 3,037 / 6,993 \\
SmolVLA~\cite{smolvla} & Flow-based & Continuous chunk & 50 & 25 & 25 & 50 & 1,254 / 2,746 & 372 / 9,658 \\
FastWAM~\cite{fastwam} & Diffusion-based & Continuous chunk & 32 & 16 & 16 & 32 & 1,915 / 2,085 & 4,352 / 5,678 \\
Cosmos Policy~\cite{cosmospolicy} & Diffusion-based & Continuous chunk & 16 & 8 & 8 & 16 & 1,998 / 2,002 & 8,080 / 1,950 \\
\midrule
Piper $\pi_{0.5}$ (Real) & Flow-based & Continuous chunk & 10 & 5 & 5 & 10 & \multicolumn{2}{c}{99 / 101 (200 physical rollouts)} \\
\bottomrule
\end{tabular*}
\end{table*}

\subsection{Policy and Baseline Configurations}
\label{subsec:policy_baseline}

\paragraph{Policy schedules and score construction.} Table~\ref{tab:policy_configs} summarizes the action-generation schedules and rollout outcomes across all evaluated policies. For token confidence on autoregressive policies, we exclude formatting/special tokens to retain only the decoded action body ($\mathcal{I}_t$) and restrict softmax renormalization to the active action vocabulary $\mathcal{V}_{\text{act}}$ ($|\mathcal{V}_{\text{act}}| = 256$ for OpenVLA and $2,048$ for the two FAST policies). For action-chunk consistency ($R < H$), translational increments are compared in a common frame and normalized by the per-axis range with a numerical stability floor of $\epsilon = 1\text{ mm}$. When rotation and gripper channels are included (\textit{All}), we equally weight XYZ discrepancy, $\text{SO}(3)$ angular difference normalized by the angular diameter (floor $1^\circ$), and binary gripper disagreement. For all chunk-predicting policies, we smooth step-level consistency with an exponential moving average (EMA, weight $0.9$), then negate and pool the scores over windows.
\paragraph{Baseline training.} For each of three random seeds, we train detectors on 210 labeled runs (30 for each of seven standard LIBERO-10 tasks) and calibrate thresholds on the successful subset of 105 disjoint validation runs. To prevent data leakage when evaluating on the 4,000-episode LIBERO-Reflect benchmark, we exclude both the standard and challenging rollouts corresponding to these 315 training and validation task/initial-state pairs ($315 \times 2 = 630$ rollouts), leaving 3,370 strictly held-out test episodes per seed. The fitted detectors and calibrated thresholds are also transferred directly to all 10,030 episodes of LIBERO-Plus.

For SAFE-LSTM~\cite{gu2025safe}, we extract the mean 2,048-D pre-logit feature over output tokens for $\pi_0$-FAST or the mean of ten 1,024-D final-denoising states for $\pi_{0.5}$, and train a 256-unit LSTM binary classifier with a sigmoid output for 1,000 epochs using Adam (learning rate $3\times 10^{-4}$, weight decay $10^{-3}$). For Hide-and-Seek~\cite{hideandseek}, we use the same $\pi_0$-FAST feature and the mean of executed action states for $\pi_{0.5}$ to train a 256-unit MLP detector for 300 epochs (batch size 64, learning rate $5\times 10^{-4}$, 50 warm-up epochs, inter-/intra-class margins $1.0 / 0.2$, and intra-loss weight $0.1$). On $\pi_{0.5}$, training retains all source successes and one failure per three successes, sampling 32 examples per class with replacement per minibatch.
For VLA-FAIL~\cite{seligmann2026vlafail}, its action-chunk consistency branch (ACC) measures predicted XYZ position disagreement across overlapping chunks, normalized by the current overlap range ($L = H-R$) and smoothed via an EMA with history weight $0.9$; when combined with its feature-novelty branch, last-layer features are scored by their Mahalanobis distance to a Gaussian fitted on successful training runs. For online monitoring, VLA-FAIL follows a disjunctive alarm rule, triggering an alert whenever either branch exceeds its respective threshold.
\paragraph{Online threshold calibration.} For online runtime monitoring ({Table~\ref{tab:runtime_hns_fixed_threshold_sensitivity}} in the main paper), an alarm is triggered at inference step $t$ (at the end of each executed action block) when the running risk $r_t = -S_t$ (negated confidence) first reaches or exceeds a step-wise threshold $\eta_t(\alpha)$. Following the standard protocol established in SAFE~\cite{gu2025safe}, Hide-and-Seek~\cite{hideandseek}, and VLA-FAIL~\cite{seligmann2026vlafail}, we calibrate online thresholds via conformal prediction~\cite{angelopoulos2023conformal} using only successful LIBERO-Reflect validation trajectories. We use 30\% of these trajectories to estimate the step-wise mean $\hat{\mu}_t$ and standard deviation $\hat{\sigma}_t$. For each trajectory in the remaining 70\%, we compute the maximum standardized residual $z_i = \max_t \frac{r_{i,t} - \hat{\mu}_t}{\hat{\sigma}_t}$. We take the $(1-\alpha)$ quantile of these maxima as $q_{1-\alpha}$ for $\alpha \in \{0.15, 0.20, 0.25\}$:
\begin{equation}
\eta_t(\alpha) = \hat{\mu}_t + q_{1-\alpha} \cdot \hat{\sigma}_t.
\end{equation}
\subsection{Evaluation Metrics and Protocols}
\label{subsec:metrics_protocols}

\paragraph{Trajectory-level reliability metrics.} With task success defined as the positive class, we evaluate offline trajectory ranking using three standard threshold-free metrics: area under the receiver operating characteristic curve (\textbf{AUROC} $\uparrow$), area under the precision--recall curve (\textbf{AUPR} $\uparrow$), and false positive rate at 95\% true positive rate (\textbf{FPR@95} $\downarrow$, measuring the fraction of failed rollouts mistakenly accepted at 95\% success recall).

\paragraph{Online monitoring metrics.} For runtime failure detection, task failure is treated as the positive class. Let $\mathcal{D}_{\text{succ}}$ and $\mathcal{D}_{\text{fail}}$ denote the sets of successful and failed test episodes, with $N_{\text{succ}} = |\mathcal{D}_{\text{succ}}|$ and $N_{\text{fail}} = |\mathcal{D}_{\text{fail}}|$. For each episode $i$, let $T_i$ be its total duration in executed control steps, and let $a_i \in [1, T_i]$ be the first control step triggering an alarm ($a_i = \infty$ if no alarm occurs). Let $\mathcal{A} = \{i \mid a_i \le T_i\}$ denote the set of alarmed episodes, and $\mathcal{D}_{\text{det}} = \mathcal{D}_{\text{fail}} \cap \mathcal{A}$ be the detected failures. Using the true positive rate $\text{TPR} = |\mathcal{D}_{\text{det}}| / N_{\text{fail}}$ and true negative rate $\text{TNR} = |\mathcal{D}_{\text{succ}} \setminus \mathcal{A}| / N_{\text{succ}}$, \textbf{Balanced Accuracy (bACC $\uparrow$)} and \textbf{Time-Weighted Accuracy (TWA $\uparrow$)} are defined as:
\begin{equation}
\begin{aligned}
\text{bACC} &= \frac{1}{2}\left(\text{TPR} + \text{TNR}\right), \\
\text{TWA} &= \frac{1}{2}\left[\text{TNR} + \frac{1}{N_{\text{fail}}} \sum_{i \in \mathcal{D}_{\text{det}}} \left(1 - \frac{a_i}{T_i}\right)\right],
\end{aligned}
\end{equation}
where $\text{TWA}$ weights each detected failure by its normalized lead time $1 - a_i / T_i$ (assigning $0$ credit to missed failures or alarms triggered at termination $a_i = T_i$).
\begin{table*}[t]
\centering
\caption{\textbf{Step-level action confidence and trajectory-level
aggregation for autoregressive policies on LIBERO-Plus.}
Probability-based and entropy-based scores use selected action-token
positions (Sec.~\ref{sec:method_predictive}).
\textbf{Top} compares token reductions under \textit{Worst} aggregation.
Least-confident selects the minimum token confidence.
\textbf{Bottom} compares trajectory-level aggregation with
Least-confident reduction fixed.
AUROC ($\uparrow$), FPR@95 ($\downarrow$, abbreviated FPR), and policy
success rates are percentages. Success is the positive class.
Within each block, the best and second-best values in each column are
\textbf{bolded} and \underline{underlined}, respectively. Shaded rows denote the default choices.
}
\label{tab:supp_plus_confidence}
\footnotesize
\setlength{\tabcolsep}{3.5pt}
\renewcommand{\arraystretch}{1.15}
\resizebox{\textwidth}{!}{%
\begin{tabular}{@{}cl*{6}{cc}@{}}
\toprule
 & \multirow{3}{*}{\textbf{Strategy}}
 & \multicolumn{6}{c}{\textbf{Token probability}}
 & \multicolumn{6}{c}{\textbf{Token entropy}} \\
\cmidrule(lr){3-8}\cmidrule(lr){9-14}
 & & \multicolumn{2}{c}{$\pi_0$-FAST~\cite{fast}}
   & \multicolumn{2}{c}{StarVLA-FAST~\cite{starvla}}
   & \multicolumn{2}{c}{OpenVLA~\cite{kim2024openvla}}
   & \multicolumn{2}{c}{$\pi_0$-FAST~\cite{fast}}
   & \multicolumn{2}{c}{StarVLA-FAST~\cite{starvla}}
   & \multicolumn{2}{c}{OpenVLA~\cite{kim2024openvla}} \\
\cmidrule(lr){3-4}\cmidrule(lr){5-6}\cmidrule(lr){7-8}
\cmidrule(lr){9-10}\cmidrule(lr){11-12}\cmidrule(lr){13-14}
 & & AUROC $\uparrow$ & FPR $\downarrow$
   & AUROC $\uparrow$ & FPR $\downarrow$
   & AUROC $\uparrow$ & FPR $\downarrow$
   & AUROC $\uparrow$ & FPR $\downarrow$
   & AUROC $\uparrow$ & FPR $\downarrow$
   & AUROC $\uparrow$ & FPR $\downarrow$ \\
\midrule
 & \textcolor[gray]{0.5}{Success rate}
 & \multicolumn{2}{c}{63.37} & \multicolumn{2}{c}{48.23} & \multicolumn{2}{c}{18.87}
 & \multicolumn{2}{c}{63.37} & \multicolumn{2}{c}{48.23} & \multicolumn{2}{c}{18.87} \\
 & First token
 & 81.73 & 51.61 & 86.51 & \underline{54.50} & 59.11 & 89.87
 & 87.80 & 37.95 & 89.18 & \underline{49.78} & 55.12 & 93.27 \\
 & Last token
 & 73.90 & 81.97 & 77.96 & 74.81 & \textbf{79.35} & \textbf{63.12}
 & 74.29 & 77.79 & 77.38 & 76.97 & \textbf{79.74} & \textbf{64.86} \\
 & Average
 & \underline{91.17} & \textbf{22.38} & \underline{86.93} & 57.73
 & 68.73 & \underline{72.85}
 & \underline{92.71} & \underline{19.15} & \textbf{90.24} & \textbf{48.05}
 & \underline{68.10} & \underline{72.78} \\
\rowcolor[gray]{0.94}
\multirow{-4}{*}[2pt]{%
  \rotatebox[origin=c]{90}{%
    \fontsize{6}{7}\selectfont\bfseries Step-level Score%
  }%
}
 & Least-confident
 & \textbf{92.18} & \underline{30.17} & \textbf{89.81} & \textbf{50.41}
 & \underline{69.47} & 80.44
 & \textbf{95.06} & \textbf{17.24} & \underline{89.61} & 52.57
 & 67.36 & 89.55 \\
\midrule
 & Average
 & 86.56 & 36.78 & \textbf{90.63} & \textbf{40.73} & 49.42 & \textbf{80.08}
 & 90.30 & 22.81 & \textbf{92.34} & \textbf{36.03} & 50.79 & \textbf{79.49} \\
\rowcolor[gray]{0.94}
 & Worst
 & \textbf{92.18} & \textbf{30.17} & \underline{89.81} & \underline{50.41}
 & \textbf{69.47} & \underline{80.44}
 & \textbf{95.06} & \textbf{17.24} & \underline{89.61} & \underline{52.57}
 & \textbf{67.36} & \underline{89.55} \\
\multirow{-3}{*}[2pt]{%
  \rotatebox[origin=c]{90}{%
    \fontsize{6}{7}\selectfont\bfseries Aggregation%
  }%
}
 & Bottom
 & \underline{90.20} & \underline{31.64} & 88.23 & 56.15
 & \underline{60.59} & 84.55
 & \underline{93.62} & \underline{18.69} & 89.14 & 53.73
 & \underline{60.44} & 90.77 \\
\bottomrule
\end{tabular}%
}
\end{table*}
\paragraph{Precision--delay trade-off (AUCPDT).} On the physical robot, we additionally report the Area Under the Curve
of Precision vs.\ Detection Time (\textbf{AUCPDT} $\downarrow$) to
summarize the trade-off between alarm precision and detection delay
across alarm thresholds. Sweeping a scalar threshold $\gamma$ over replanning-step risks received strictly before termination ($t < T_i$), let $\mathcal{A}(\gamma) = \{i \mid a_i(\gamma) < T_i\}$ be the set of alarmed episodes. Unlike bACC and TWA, AUCPDT requires $a_i(\gamma) < T_i$ because an alarm at the episode horizon $T_i$ offers no latency reduction over automatic termination-time detection and leaves no time for physical intervention. We define failure-alarm precision $P(\gamma)$ and mean normalized detection delay $D(\gamma)$ ($1.0$ for missed failures):
\begin{equation}
\begin{aligned}
P(\gamma) &= \frac{|\mathcal{D}_{\text{fail}} \cap \mathcal{A}(\gamma)|}{|\mathcal{A}(\gamma)|}, \\
D(\gamma) &= \frac{1}{N_{\text{fail}}} \sum_{i \in \mathcal{D}_{\text{fail}}} \min\left(1, \frac{a_i(\gamma)}{T_i}\right).
\end{aligned}
\end{equation}
Sorting operating points so that precision $P$ increases monotonically from the baseline failure prevalence $p_0 = N_{\text{fail}} / (N_{\text{succ}} + N_{\text{fail}})$ to $1.0$, $\text{AUCPDT}$ integrates the normalized delay curve over precision:
\begin{equation}
\text{AUCPDT} = \int_{p_0}^{1} D(P)\, \mathrm{d}P,
\end{equation}
Lower values indicate earlier warnings at high precision.

\section{Additional Results}
\label{sec:add_results}

\subsection{Results on LIBERO-Plus}
\label{subsec:libero_plus}

\paragraph{Step-level action confidence.}
Following Sec.~\ref{sec:method_predictive} of the main paper, the upper block of
Table~\ref{tab:supp_plus_confidence} compares token reductions under
Worst temporal aggregation. For $\pi_0$-FAST, Least-confident gives the
highest AUROC for both probability (92.18\%) and entropy (95.06\%),
and Average gives the lowest probability-based FPR@95 (22.38\%).
For StarVLA-FAST, Least-confident leads on both metrics for probability,
and Average leads on both for entropy.

\paragraph{Step-level action consistency.}
Following Sec.~\ref{sec:method_behavioral} of the main paper, the upper block of
Table~\ref{tab:supp_plus_consistency} compares reductions over
overlapping actions using aligned XYZ translations, full-chunk
normalization, and Worst temporal aggregation. Least-consistent
achieves the highest AUROC on five of six policies and the lowest
FPR@95 on four.

\paragraph{Temporal aggregation.}
Following Sec.~\ref{sec:method_temporal} of the main paper, the lower blocks of
Tables~\ref{tab:supp_plus_confidence} and~\ref{tab:supp_plus_consistency}
compare Average, Worst, and Bottom with the step-level reduction fixed.
For token confidence, Worst gives the highest AUROC for both scores
on $\pi_0$-FAST and OpenVLA.
For action consistency, all three aggregation strategies achieve at
least 95.92\% AUROC on every policy. Worst stays within 0.83 percentage
points of the best AUROC for each policy and achieves the highest
AUROC and lowest FPR@95 on FastWAM.

\begin{table*}[t]
\centering
\caption{\textbf{Step-level action consistency and trajectory-level
aggregation for diffusion- or flow-based policies on LIBERO-Plus.}
We additionally include $\pi_0$-FAST as an autoregressive policy that
predicts action chunks. Both blocks use aligned XYZ translations and
full-chunk normalization (Sec.~\ref{sec:method_behavioral}).
\textbf{Top} compares reductions over overlapping actions under
\textit{Worst} aggregation. Least-consistent negates the largest
discrepancy to obtain $S_t$.
\textbf{Bottom} compares trajectory-level aggregation with
Least-consistent reduction fixed.
AUROC ($\uparrow$), FPR@95 ($\downarrow$, abbreviated FPR), and policy
success rates are percentages. Success is the positive class.
Within each block, the best and second-best values in each column are
\textbf{bolded} and \underline{underlined}, respectively. Shaded rows denote the default choices.}
\label{tab:supp_plus_consistency}
\footnotesize
\setlength{\tabcolsep}{3.5pt}
\renewcommand{\arraystretch}{1.15}
\resizebox{\textwidth}{!}{%
\begin{tabular}{@{}cl*{6}{cc}@{}}
\toprule
 & \multirow{3}{*}{\textbf{Strategy}}
 & \multicolumn{8}{c}{\textbf{VLAs}}
 & \multicolumn{4}{c}{\textbf{WAMs}} \\
\cmidrule(lr){3-10}\cmidrule(lr){11-14}
 & & \multicolumn{2}{c}{$\pi_0$-FAST~\cite{fast}}
   & \multicolumn{2}{c}{$\pi_{0.5}$~\cite{intelligence2025pi_}}
   & \multicolumn{2}{c}{X-VLA~\cite{zheng2026x}}
   & \multicolumn{2}{c}{SmolVLA~\cite{smolvla}}
   & \multicolumn{2}{c}{FastWAM~\cite{fastwam}}
   & \multicolumn{2}{c}{Cosmos Policy~\cite{cosmospolicy}} \\
\cmidrule(lr){3-4}\cmidrule(lr){5-6}\cmidrule(lr){7-8}
\cmidrule(lr){9-10}\cmidrule(lr){11-12}\cmidrule(lr){13-14}
 & & AUROC $\uparrow$ & FPR $\downarrow$
   & AUROC $\uparrow$ & FPR $\downarrow$
   & AUROC $\uparrow$ & FPR $\downarrow$
   & AUROC $\uparrow$ & FPR $\downarrow$
   & AUROC $\uparrow$ & FPR $\downarrow$
   & AUROC $\uparrow$ & FPR $\downarrow$ \\
\midrule
 & \textcolor[gray]{0.5}{Success rate}
 & \multicolumn{2}{c}{63.37} & \multicolumn{2}{c}{84.24} & \multicolumn{2}{c}{30.28}
 & \multicolumn{2}{c}{3.71} & \multicolumn{2}{c}{43.39} & \multicolumn{2}{c}{80.56} \\
 & First action
 & 98.20 & 8.55 & 96.69 & 18.91 & 97.15 & 17.79
 & 94.87 & 33.31 & \underline{96.85} & \underline{20.52} & 97.82 & 10.72 \\
 & Last action
 & 98.17 & \textbf{7.62} & 96.62 & \underline{17.01} & 96.81 & 21.18
 & 93.68 & 37.72 & 95.68 & 31.35 & 97.82 & 11.33 \\
 & Average
 & \underline{98.28} & 8.93 & \underline{96.85} & 17.90
 & \textbf{98.37} & \textbf{3.92}
 & \underline{95.87} & \underline{24.45} & 96.77 & 20.94
 & \underline{98.45} & \underline{6.15} \\
\rowcolor[gray]{0.94}
\multirow{-4}{*}[2pt]{%
  \rotatebox[origin=c]{90}{%
    \fontsize{6}{7}\selectfont\bfseries Step-level Score%
  }%
}
 & Least-consistent
 & \textbf{98.41} & \underline{7.92} & \textbf{97.20} & \textbf{16.07}
 & \underline{97.66} & \underline{5.95}
 & \textbf{96.39} & \textbf{23.63} & \textbf{97.17} & \textbf{19.85}
 & \textbf{98.46} & \textbf{5.85} \\
\midrule
 & Average
 & \textbf{98.66} & \textbf{4.22} & \textbf{98.03} & \textbf{11.20}
 & \textbf{97.89} & 9.02
 & 95.92 & 27.01 & 96.60 & 22.68 & \textbf{98.69} & \underline{5.74} \\
\rowcolor[gray]{0.94}
 & Worst
 & \underline{98.41} & 7.92 & 97.20 & 16.07
 & \underline{97.66} & \underline{5.95}
 & \underline{96.39} & \underline{23.63} & \textbf{97.17} & \textbf{19.85}
 & 98.46 & 5.85 \\
\multirow{-3}{*}[2pt]{%
  \rotatebox[origin=c]{90}{%
    \fontsize{6}{7}\selectfont\bfseries Aggregation%
  }%
}
 & Bottom
 & 98.30 & \underline{7.89} & \underline{97.29} & \underline{13.66}
 & \underline{97.66} & \textbf{5.83}
 & \textbf{96.41} & \textbf{21.32} & \underline{97.13} & \underline{20.02}
 & \underline{98.54} & \textbf{5.54} \\
\bottomrule
\end{tabular}%
}
\end{table*}

\subsection{Ablation Studies}
\label{subsec:ablations}

\paragraph{Selecting decoded action positions yields the largest gain in
trajectory discrimination.}
Table~\ref{tab:supp_token_ablation} isolates the effects of token
position selection ($\mathcal{I}_t$) and renormalization over the action
vocabulary ($\mathcal{V}_{\text{act}}$) for $\pi_0$-FAST on LIBERO-Reflect.
When all emitted positions are retained, restricting the vocabulary
raises AUROC from 66.94\% to 73.85\%. With the full vocabulary fixed, scoring only decoded action positions raises AUROC by 14.09 percentage points, from 66.94\% to 81.03\%, and lowers FPR@95 from 88.73\% to 48.23\%. Applying vocabulary restriction after position selection further raises AUROC to 81.17\% and lowers FPR@95 to 46.67\%.
\begin{table}[t]
\centering
\caption{Ablation of token position selection ($\mathcal{I}_t$)
and vocabulary restriction ($\mathcal{V}_{\text{act}}$) for
$\pi_0$-FAST on LIBERO-Reflect. Cells report AUROC $\uparrow$ and
FPR@95 $\downarrow$, both in percent.}
\label{tab:supp_token_ablation}
\footnotesize
\setlength{\tabcolsep}{4pt}
\renewcommand{\arraystretch}{1.1}
\begin{tabular*}{\columnwidth}{@{\extracolsep{\fill}}lcc@{}}
\toprule
\textbf{Token Positions}
 & \shortstack[c]{\textbf{Full Vocab.}\\(257K)}
 & \shortstack[c]{\textbf{Action Vocab.}\\(2,048)} \\
\midrule
All emitted positions
 & 66.94 / 88.73  & 73.85 / 73.17 \\
Decoded action body ($\mathcal{I}_t$)
 & 81.03 / 48.23 & \textbf{81.17 / 46.67} \\
\bottomrule
\end{tabular*}
\end{table}

\paragraph{Intrinsic uncertainty signals remain effective under matched observation horizons, although aggressive prefix truncation discards late-stage failure cues.}
In fixed-horizon benchmarks, failed rollouts typically run until timeout and thus span more control steps than successful executions. A natural question then arises: does worst-window pooling (\emph{Worst}) merely exploit trajectory duration\textemdash{}since longer rollouts inevitably offer more opportunities to encounter a low-confidence window\textemdash{}or do intrinsic uncertainty signals capture genuine behavioral instability? To disentangle our intrinsic signals from rollout length, we truncate LIBERO-Reflect trajectories before scoring and compare both autoregressive token confidence (\emph{Entropy}, the negative maximum entropy over decoded action-token positions at each replanning step $t$ for $\pi_0$-FAST) and translational action-chunk consistency (XYZ, corresponding to the step-level consistency score $S_t$) against a naive duration heuristic (\emph{Length}, the negative number of observed control steps $-T_{\text{obs}}$). For both \emph{Entropy} and \emph{XYZ}, \emph{Worst} takes the lowest mean confidence over any 10-step window within the observed prefix, and all three scores are evaluated on the same rollouts matched by episode ID. Concretely, we evaluate four observation horizons: \emph{Full rollout}, \emph{Task-min} (truncating all rollouts of a given policy--task pair to the shortest recorded duration of that pair, ranging from $65$--$398$ steps for $\pi_0$-FAST and $64$--$354$ steps for $\pi_{0.5}$), and fixed prefix cutoffs at \emph{100 steps} and \emph{150 steps} (retaining only rollouts that reach the respective cutoff).

\begin{table}[t]

\centering
\caption{\textbf{Effect of trajectory prefix truncation on LIBERO-Reflect.}
We report trajectory-level AUROC (\%) pooled across tasks. Within each policy and row, all metrics are evaluated on the exact same cohort of $N$  rollouts matched by episode ID. \emph{Length} ranks episodes by negative observed duration ($-T_{\text{obs}}$), while \emph{Entropy} and \emph{XYZ} apply \emph{Worst} pooling within the observed prefix.}
\label{tab:truca_pooled}
\footnotesize
\setlength{\tabcolsep}{2pt}
\begin{tabular*}{\columnwidth}{@{}l@{\extracolsep{\fill}}rrrrrrr@{}}
\toprule
 & \multicolumn{4}{c}{$\pi_0$-FAST~\cite{fast}} & \multicolumn{3}{c}{$\pi_{0.5}$~\cite{intelligence2025pi_}} \\
\cmidrule(lr){2-5}\cmidrule(l){6-8}
\textbf{Horizon} & $N$ & \textbf{Length} & \textbf{Entropy} & \textbf{XYZ} & $N$ & \textbf{Length} & \textbf{XYZ} \\
\midrule
Full rollout & 4,000 & 96.59 & 81.19 & 92.32 & 4,000 & 94.87 & 94.77 \\
Task-min     & 4,000 & 60.37 & 69.13 & 73.55 & 4,000 & 60.63 & 74.89 \\
100 steps    & 3,447 & 50.00 & 63.87 & 70.04 & 3,418 & 50.00 & 68.02 \\
150 steps    & 2,594 & 50.00 & 69.15 & 73.34 & 2,443 & 50.00 & 71.98 \\
\bottomrule
\end{tabular*}
\end{table}

\begin{figure*}[t]
\centering
\includegraphics[width=0.75\textwidth]{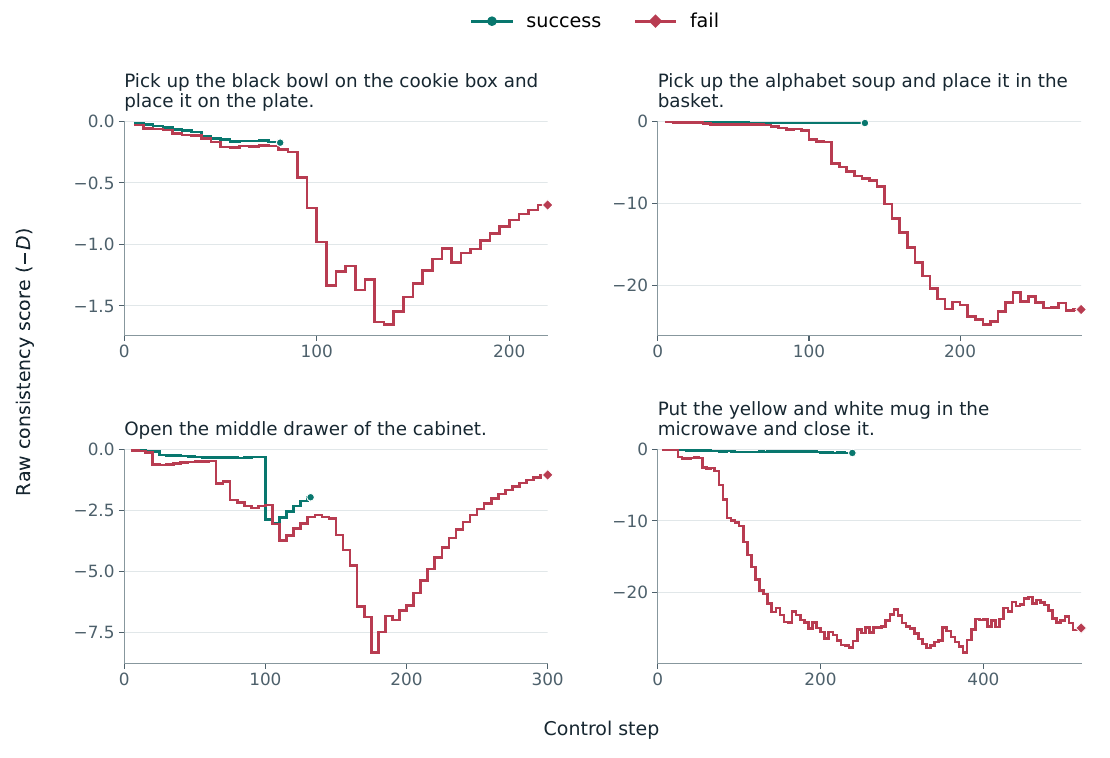}
\caption{\textbf{Illustrative raw consistency traces ($-D_t$) for paired successful (green) and failed (red) $\pi_0$-FAST rollouts on LIBERO-Reflect.} Successful and failed executions often share nearly identical consistency profiles during initial reaching (e.g., before step 80 in top-left or step 100 in bottom-left) and only diverge sharply during subsequent contact-rich manipulation. Truncating trajectories at the earliest success termination (green circle) or at step 100 cuts off the post-divergence failure drop, whereas earlier failure onset (bottom-right) is already captured within the prefix.}
\label{fig:truncation_traces}
\end{figure*}
From the results in Table~\ref{tab:truca_pooled} and the temporal traces in Fig.~\ref{fig:truncation_traces}, we have the following observations.
\textbf{First}, on complete trajectories (\emph{Full rollout}), the naive \emph{Length} heuristic achieves artificially high AUROCs ($96.59\%$ on $\pi_0$-FAST and $94.87\%$ on $\pi_{0.5}$). We stress that this is a post-hoc artifact of benchmark timeout rules, as total duration only becomes available after an episode terminates.
\textbf{Second}, both \emph{Entropy} and \emph{XYZ} consistency remain clearly predictive when duration cues are suppressed or completely eliminated. Under \emph{Task-min}, \emph{Length} drops to $60.37\%$ and $60.63\%$ (exceeding $50\%$ only because the shortest cutoff varies across the 40 tasks), whereas \emph{Entropy} and \emph{XYZ} reach $69.13\%$ and $73.55\%$ on $\pi_0$-FAST, and \emph{XYZ} reaches $74.89\%$ on $\pi_{0.5}$. Under strict global cutoffs of \emph{100 steps} and \emph{150 steps}\textemdash{}where observed duration is identical across all eligible rollouts and \emph{Length} collapses to random chance ($50.00\%$)\textemdash{}both intrinsic signals consistently maintain substantial discriminative power ($63.87\%$--$73.34\%$ on $\pi_0$-FAST and $68.02\%$--$71.98\%$ on $\pi_{0.5}$), confirming that their effectiveness does not rely on trajectory duration.
\textbf{Third}, we stress that truncating trajectories to the shortest rollout (\emph{Task-min}) or fixed early prefixes is an overly conservative protocol that underestimates the true discriminative power of intrinsic signals. As illustrated in Fig.~\ref{fig:truncation_traces} (top-left and bottom-left), successful and failed rollouts frequently exhibit nearly identical consistency profiles during initial unobstructed reaching and only diverge during later, contact-rich stages such as grasping, drawer pulling, or placement. When a fast successful trial terminates around step 80 (green circle in Fig.~\ref{fig:truncation_traces}, top-left), truncating the paired failed rollout at the same step (\emph{Task-min}) or at step 100 prematurely cuts off the sharp consistency collapse that materializes between steps 90 and 150. This directly explains why relaxing the prefix cutoff from \emph{100 steps} to \emph{150 steps} noticeably recovers performance for both \emph{Entropy} (from $63.87\%$ to $69.15\%$) and \emph{XYZ} (from $70.04\%$ to $73.34\%$ on $\pi_0$-FAST, and from $68.02\%$ to $71.98\%$ on $\pi_{0.5}$). When failures begin during the approach, intrinsic signals can still distinguish outcomes from short prefixes.

\subsection{Qualitative Results}
\label{subsec:qualitative}
\begin{figure*}[t]
\centering
\includegraphics[width=\textwidth]{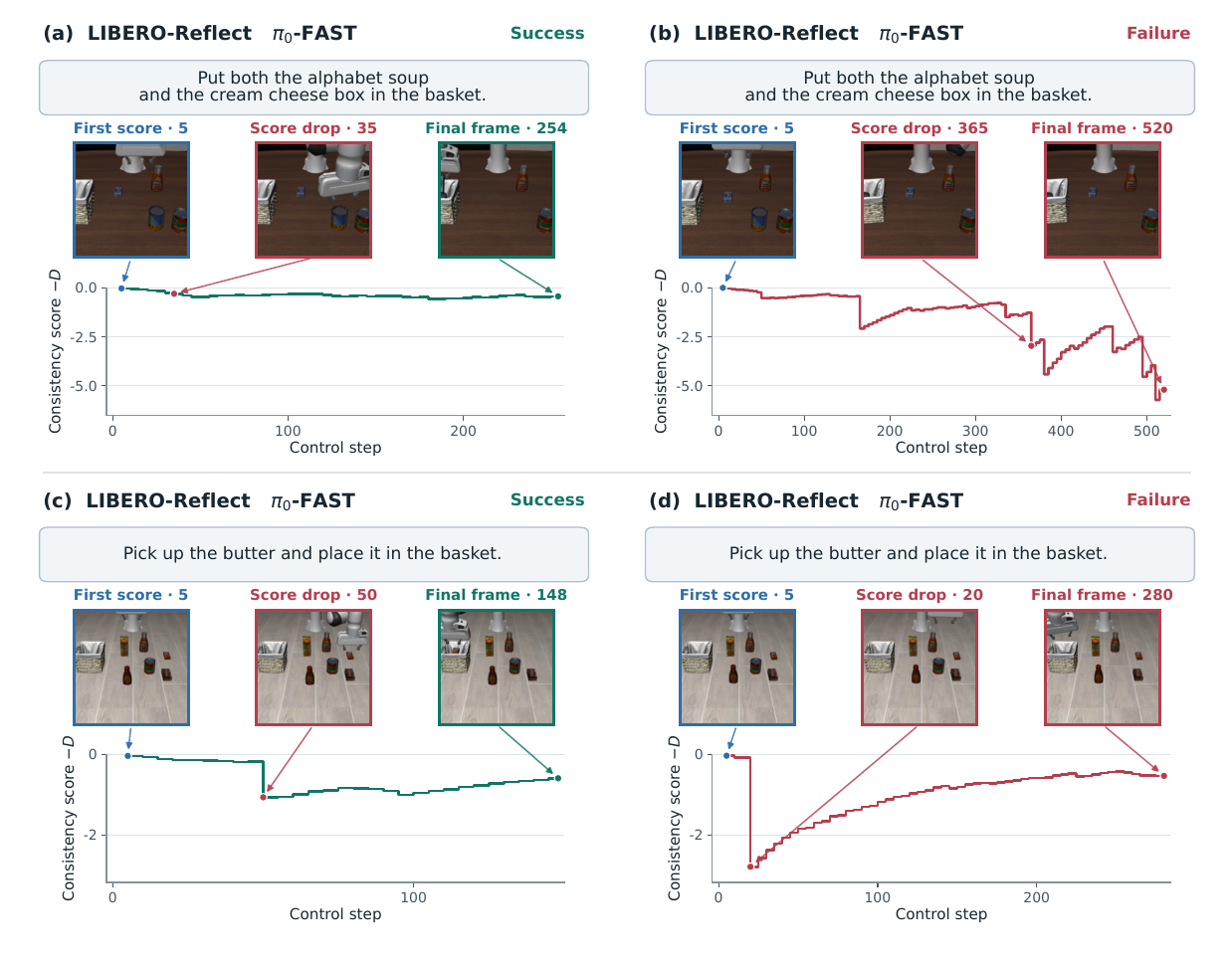}
\caption{\textbf{Qualitative consistency traces on LIBERO-Reflect.} Each row pairs a successful (left) and a failed (right) $\pi_0$-FAST rollout on a shared vertical scale using the multi-channel consistency score ($-D_t$). \textbf{(a, b)} In the soup-and-cream-cheese task, the successful rollout maintains $-D_t \ge -0.58$, whereas the failed rollout drops sharply to $-5.72$ prior to timeout. \textbf{(c, d)} In the butter task, the failed rollout drops to $-2.79$ as early as step 20 before returning to $-0.53$ as the arm stalls, illustrating why peak/worst discrepancy captures early failure onset even if later plans agree.}
\label{fig:qualitative_simulation}
\end{figure*}

\begin{figure*}[t!]
\centering
\includegraphics[width=\textwidth]{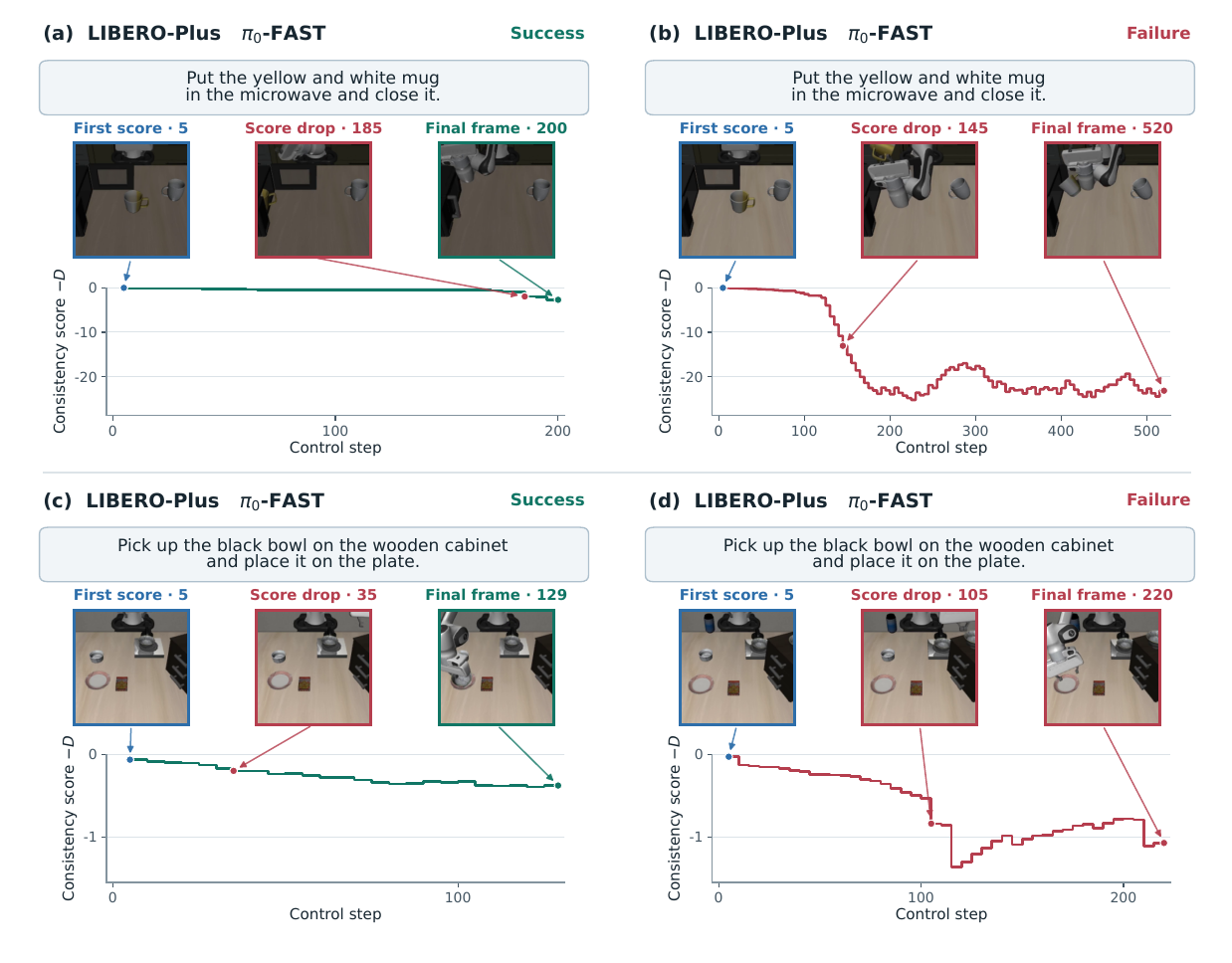}
\caption{\textbf{Qualitative consistency traces on LIBERO-Plus.} Paired successful (left) and failed (right) $\pi_0$-FAST rollouts under lighting perturbations in the microwave task \textbf{(a, b)} and layout perturbations in the bowl-to-plate task \textbf{(c, d)}. While successful trajectories remain above $-2.71$ and $-0.39$, respectively, failed rollouts experience pronounced consistency drops (reaching $-25.21$ in \textbf{(b)} and $-1.36$ in \textbf{(d)}) well before episode termination.}
\label{fig:qualitative_plus}
\end{figure*}

\begin{figure*}[t!]
\centering
\includegraphics[width=\textwidth]{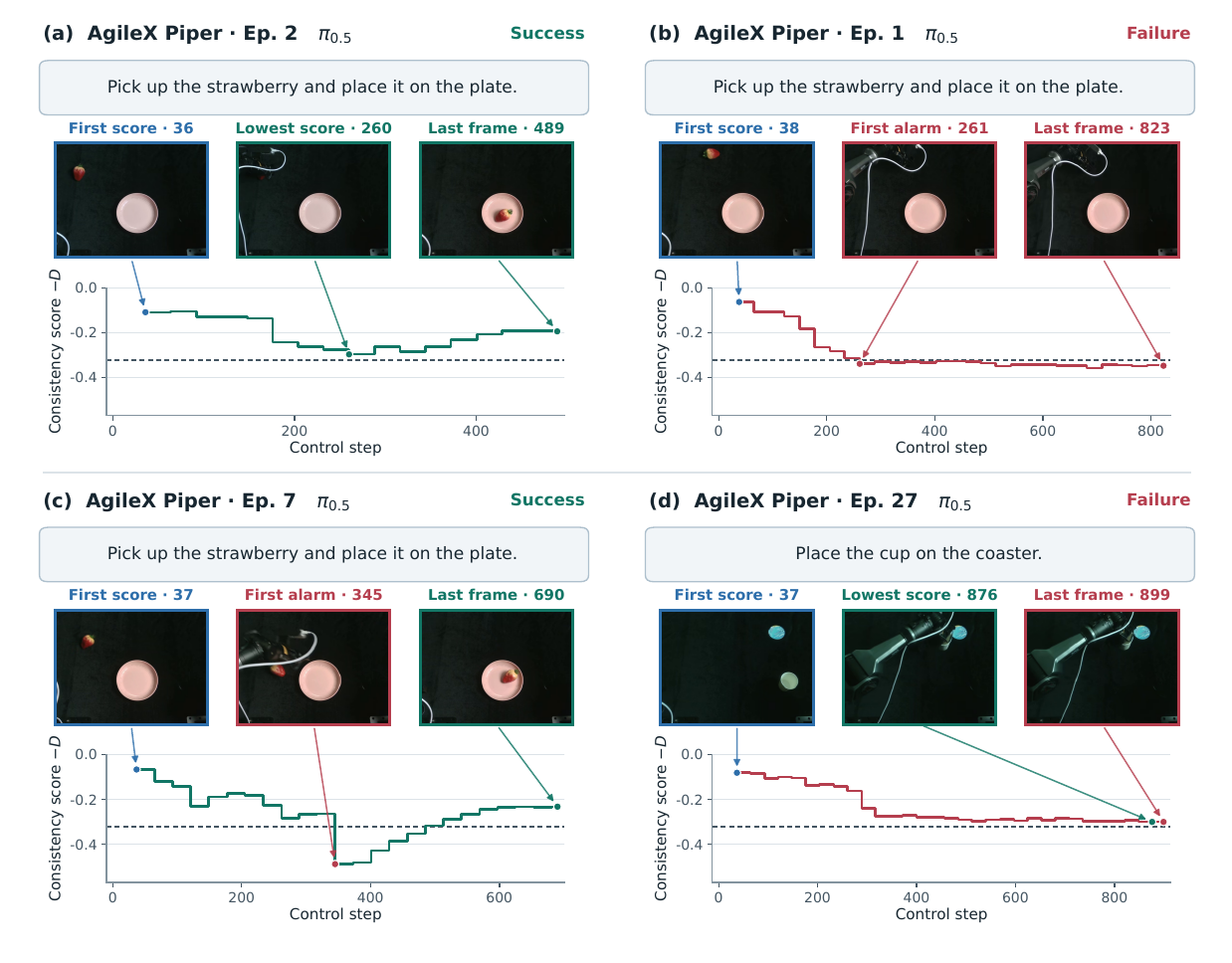}
\caption{\textbf{Online consistency monitoring on the physical AgileX Piper arm.} All four $\pi_{0.5}$ rollouts share a unified vertical scale and online alarm threshold ($\eta = -0.323$, dashed line), showing the initial observation, first alarm (or minimum-score frame if unalarmed), and final frame. \textbf{(a, b)} Standard success without alarm versus persistent drop triggering an early alarm 18.7\,s (562 steps) before timeout. \textbf{(c)} Transient drop to $-0.488$ during recovery in a successful trial. \textbf{(d)} In this failed rollout, the minimum consistency score of $-0.300$ remains just above the alarm threshold.}
\label{fig:qualitative_piper}
\end{figure*}

\paragraph{Qualitative consistency traces.}
Figures~\ref{fig:qualitative_simulation}--\ref{fig:qualitative_piper} show step-wise consistency traces ($-D_t$) across LIBERO-Reflect, LIBERO-Plus, and the physical AgileX Piper arm. In these examples, failed rollouts generally exhibit pronounced drops before timeout, whereas successful executions remain comparatively stable. Score drops followed by recovery---arising from brief hesitation (Fig.~\ref{fig:qualitative_piper}(c)) or post-failure stalling (Fig.~\ref{fig:qualitative_simulation}(d))---motivate worst-window pooling and first-crossing alarms. On the Piper arm (Fig.~\ref{fig:qualitative_piper}), the unified alarm threshold ($\eta = -0.323$) is set to the 5th percentile of episode minima across 16 successful calibration trials.

\end{document}